\documentclass[10pt,letterpaper]{article}

\usepackage[top=1.0cm,bottom=3.2cm,left=2.5cm,right=2.5cm]{geometry}
\usepackage{iftex}
  \usepackage[T1]{fontenc}
  \usepackage[utf8]{inputenc}
  \DeclareFontFamily{T1}{sans}{}
  \DeclareFontShape{T1}{sans}{m}{n}{<-> resources/sans}{}
  \DeclareFontShape{T1}{sans}{b}{n}{<-> resources/sans}{}
  \DeclareFontShape{T1}{sans}{bx}{n}{<-> resources/sans}{}
  \pdfmapline{+sans < resources/Bold.ttf <T1-WGL4.enc}
  
  \DeclareFontFamily{T1}{sansmedium}{}
  \DeclareFontShape{T1}{sansmedium}{m}{n}{<-> resources/sansmedium}{}
  \pdfmapline{+sansmedium < resources/Medium.ttf <T1-WGL4.enc}
  \usepackage[varqu,scaled=0.95]{zi4}
  \usepackage{CJKutf8}
  \newcommand{\cjkbegin}{\begin{CJK}{UTF8}{gbsn}}
  \newcommand{\cjkend}{\end{CJK}}
\usepackage{microtype}

\usepackage{amsmath,amssymb,amsthm}
\newtheorem{proposition}{Proposition}

\usepackage{booktabs,tabularx}
\usepackage{graphicx}
\usepackage[labelfont={sf,bf},labelsep=quad,font=normalsize,
            justification=justified,singlelinecheck=false,skip=6pt]{caption}
\usepackage{xspace}
\usepackage{enumitem}
\usepackage[most]{tcolorbox}
\usepackage{fontawesome5}
\newcolumntype{L}{>{\raggedright\arraybackslash}X}
\newcolumntype{P}[1]{>{\raggedright\arraybackslash}p{#1}}

\usepackage{xcolor}
\usepackage{tikz}
\usetikzlibrary{arrows.meta,positioning,fit,backgrounds}

\usepackage[numbers,square,sort&compress]{natbib}

\PassOptionsToPackage{hyphens}{url}
\usepackage{url}
\usepackage{hyperref}

\definecolor{pkured}{HTML}{8B1A1A}

\hypersetup{
  colorlinks=true,
  linkcolor=pkured,
  citecolor=pkured,
  urlcolor=pkured,
  pdftitle={ESPA: An Efficient and Secure Personal Assistant Powered by Trillion-Parameter Models on Consumer Devices},
  pdfauthor={Zhixuan Liu, Ziyue Xu, Yixing Zhang, Zhuoyu Wu, Yufan Deng, Ruiyang Si, Kewei Zhang, Zhen Dong, Yuqi Su, Daquan Zhou}
}
\makeatletter
\renewcommand{\section}{\@startsection{section}{1}{\z@}%
  {2.4ex plus 0.6ex minus 0.3ex}{1.0ex plus 0.2ex}%
  {\fontsize{14.4}{17}\sffamily\bfseries\color{pkured}}}
\renewcommand{\subsection}{\@startsection{subsection}{2}{\z@}%
  {2.0ex plus 0.5ex minus 0.2ex}{0.8ex plus 0.2ex}%
  {\fontsize{12}{14.5}\sffamily\bfseries\color{pkured}}}
\renewcommand{\subsubsection}{\@startsection{subsubsection}{3}{\z@}%
  {1.6ex plus 0.4ex minus 0.2ex}{0.6ex plus 0.2ex}%
  {\normalsize\sffamily\bfseries\color{pkured}}}
\renewcommand{\paragraph}{\@startsection{paragraph}{4}{\z@}%
  {1.0ex plus 0.4ex minus 0.2ex}{-0.6em}%
  {\normalsize\sffamily\bfseries}}
\def\@seccntformat#1{\csname the#1\endcsname\hspace{1.1em}}
\makeatother

\newcommand{\leadin}[1]{\textsf{\textbf{#1}}}

\newcommand{\sys}{ESPA\xspace}

\newcommand{\proexpertpool}{765.6\,GiB\xspace}

\newcommand{\papertitle}{ESPA: An Efficient and Secure Personal Assistant\\Powered by Trillion-Parameter Models on Consumer Devices}
\newcommand{\projectpage}{https://dagroup-pku.github.io/ESPAxLUMI.github.io/}
\newcommand{\githubrepo}{https://github.com/DAGroup-PKU/ESPA}
\newcommand{\linkline}[3]{#1\enspace{\fontsize{7.92}{10}\selectfont\sffamily\bfseries #2}\enspace\href{#3}{\textcolor{pkured}{\fontsize{9}{11}\fontfamily{cmtt}\selectfont #3}}}

\begin{document}

{\setlength{\parskip}{0pt}%
{\noindent
 \raisebox{-.5\height}[6.5mm][6.5mm]{\includegraphics[width=42mm]{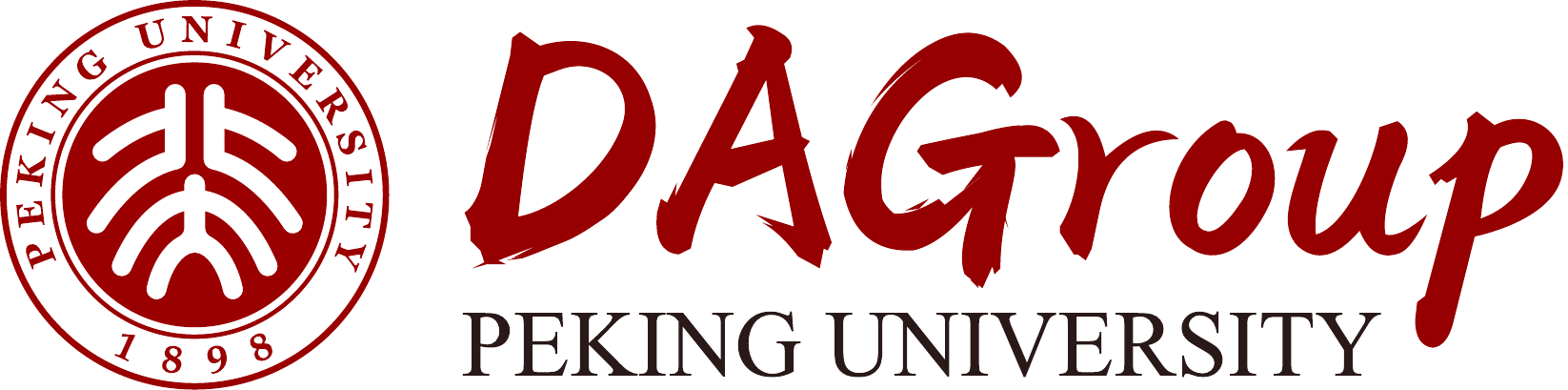}}%
 \hfill%
 \raisebox{-.5\height}{\includegraphics[width=34.8mm]{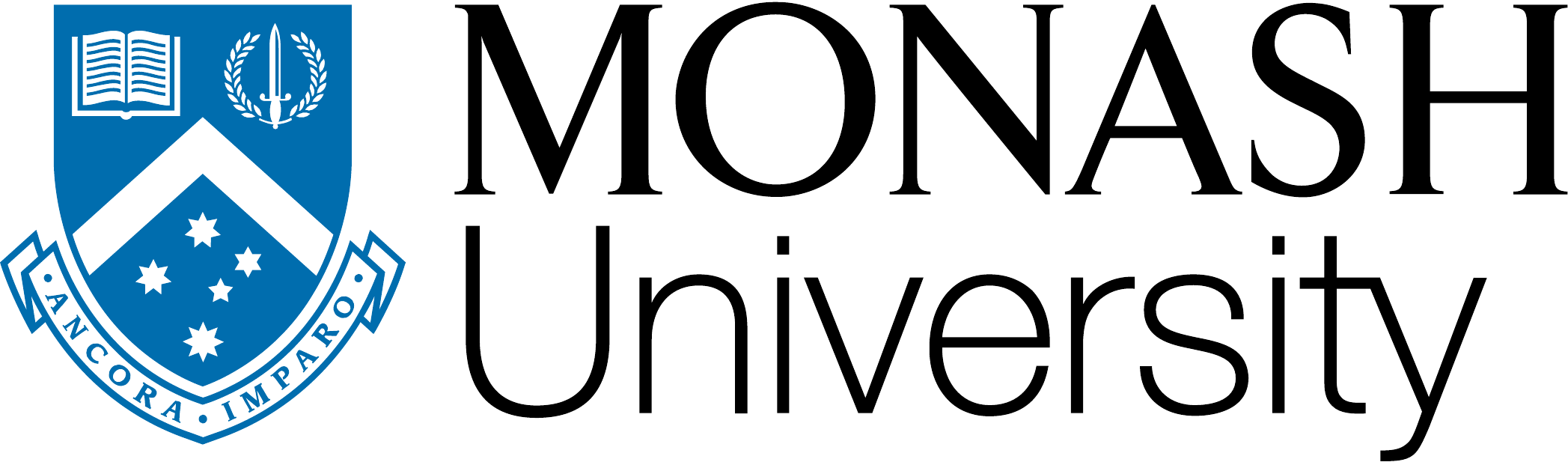}}%
 \hfill%
 \raisebox{-.5\height}{\includegraphics[width=26mm]{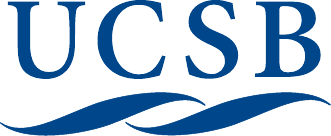}}\par}
\vspace{3mm}
{\color{pkured}\hrule height 2.5pt}\par
\vspace{6mm}
{\centering\sffamily\bfseries\fontsize{15.3}{19}\selectfont\papertitle\par}
\vspace{6mm}
{\color{pkured}\hrule height 0.5pt}\par
\vspace{6mm}
{\centering
 \newcommand{\espaSup}[1]{{\normalfont\textsuperscript{#1}}}%
 \newcommand{\espaName}[2]{\mbox{#1\espaSup{#2}}}%
 {\sffamily\bfseries\fontsize{12}{15}\selectfont
  \espaName{Zhixuan Liu}{1\ensuremath{\ast}}\hspace{.85em}%
  \espaName{Ziyue Xu}{1\ensuremath{\ast}}\hspace{.85em}%
  \espaName{Yixing Zhang}{1\ensuremath{\ast}}\hspace{.85em}%
  \espaName{Zhuoyu Wu}{1,2\ensuremath{\ast}}\hspace{.85em}%
  \espaName{Yufan Deng}{1}\par
  \espaName{Ruiyang Si}{1}\hspace{1.2em}%
  \espaName{Kewei Zhang}{1}\hspace{1.2em}\espaName{Zhen Dong}{3}\hspace{1.2em}%
  \espaName{Yuqi Su}{1\textdagger}\hspace{1.2em}%
  \espaName{Daquan Zhou}{1\textdagger}\par}
 \vspace{2.8mm}
 {\fontsize{10}{12}\selectfont
  \fontfamily{sansmedium}\selectfont
  \mbox{\espaSup{1}DAGroup, Peking University}\hspace{2.5em}%
  \mbox{\espaSup{2}Monash University}\hspace{2.5em}%
  \mbox{\espaSup{3}UCSB}\par}
 \vspace{2.5mm}
 {\normalfont\fontsize{10}{12}\selectfont
  \espaSup{\ensuremath{\ast}}Equal Contribution,\enspace
  \espaSup{\textdagger}Corresponding Authors\par}
}
\vspace{6mm}
\begin{tcolorbox}[enhanced,colback=pkured!6,colframe=pkured!60,boxrule=.4pt,arc=2mm,
 left=6mm,right=6mm,top=4mm,bottom=4mm,before skip=0pt]
 {\centering\fontsize{12}{12}\selectfont\sffamily\bfseries\color{pkured}Abstract\par}
 \vspace{3mm}
 {\fontsize{10}{12}\selectfont\setlength{\parskip}{0pt}Personal AI assistants significantly enhance individual productivity, yet their reliance on cloud-based inference raises substantial privacy concerns. Local deployment offers a promising alternative, but deploying frontier large-scale language models on consumer devices such as laptops and cellphones remains challenging.
Our key insight is that the effective inference capacity of local devices can be substantially enhanced by chunking input tokens and distributing model weights across the entire memory hierarchy, rather than relying solely on memory resources conventionally allocated for large-model inference. With systematic co-optimization of computation and memory access, inference throughput can be further improved by overlapping data movement with computation and proactively predicting cache reuse patterns.
Building on this insight, we introduce ESPA, an efficient and secure on-device personal assistant that minimizes redundant data movement across the entire agent stack while enforcing user-authorized access to sensitive personal data through sandboxed execution. ESPA integrates three complementary innovations: LUMI, a hierarchical expert caching engine that enables bit-exact inference for models exceeding native device memory capacity; Log-Structured Context, which eliminates redundant context processing through incremental cache reuse; and FusedSearch, which consolidates multi-round information retrieval into a single bounded operation, reducing both context overhead and data movement.
Notably, ESPA runs a 1.6T-parameter model on a laptop with a 24 GB GPU and a 748B-parameter model on a phone with 12 GB of memory, supporting models 2.1× and 16× larger than prior local systems, respectively. It achieves up to 15× faster decoding than oMLX, reduces follow-up time-to-first-token from 3 s to below 0.1 s, and reduces the volume of retrieved text returned to the model by 6.3×. These results demonstrate the feasibility of efficient, large-scale personal intelligence without relinquishing control of sensitive personal data.
\par}
 \vspace{3mm}
 {\fontsize{9}{11}\selectfont\setlength{\parskip}{5pt}%
 \linkline{\raisebox{-0.2em}{\includegraphics[width=.025\linewidth]{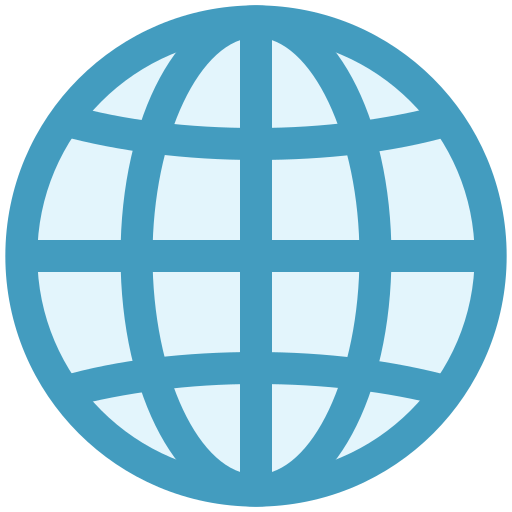}}}{Project Page:}{\projectpage}\par
 \linkline{\raisebox{-0.2em}{\includegraphics[width=.025\linewidth]{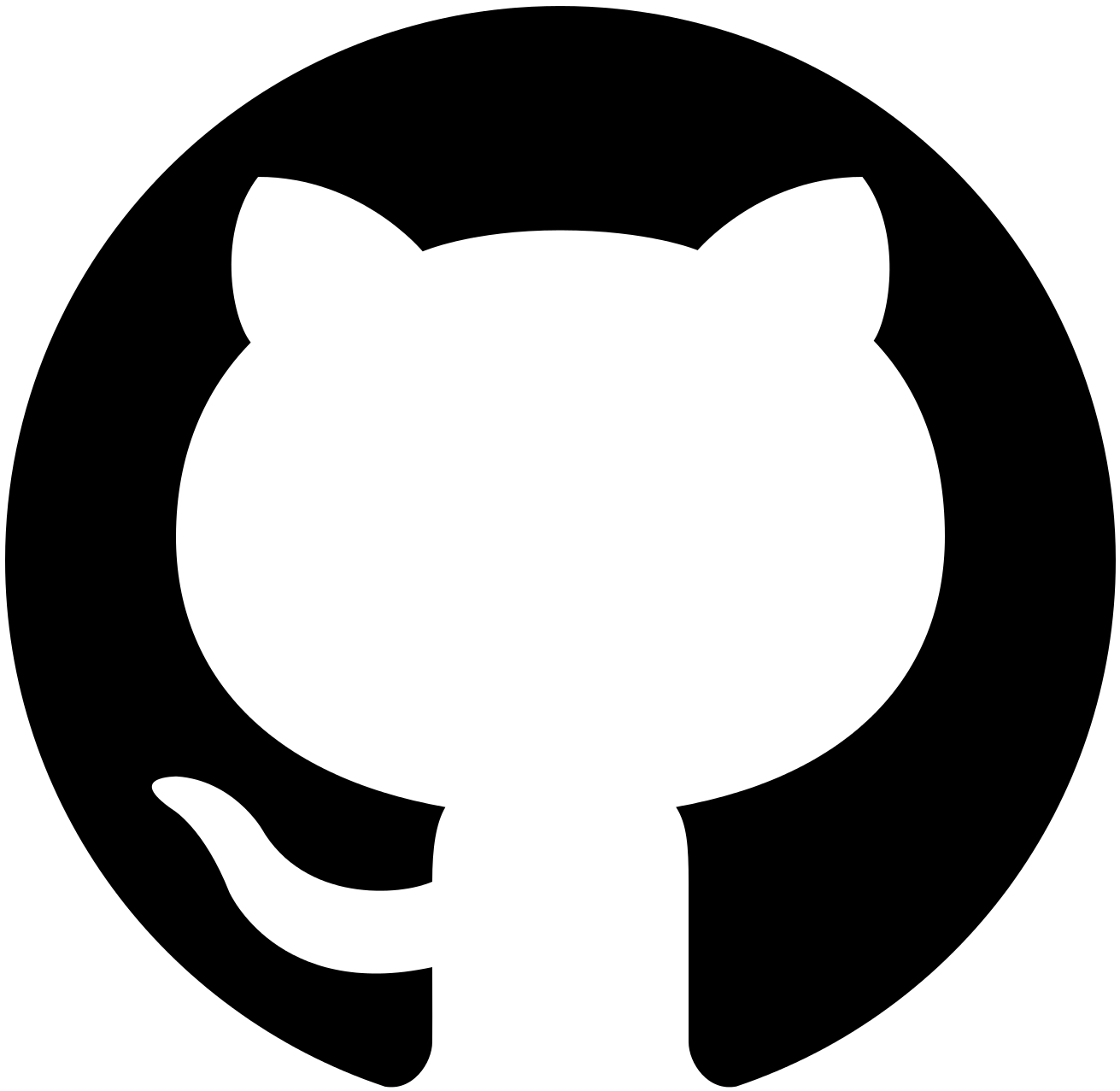}}}{GitHub Repo:}{\githubrepo}\par
 \faEnvelope[regular]\enspace{\fontsize{7.92}{10}\selectfont\sffamily\bfseries Corresponding Authors:}\enspace{\fontsize{9}{11}\selectfont\rmfamily\color{black}Daquan Zhou and Yuqi Su}\par}
\end{tcolorbox}
}

\begin{figure}[t!]
  \centering
  \includegraphics[width=\linewidth]{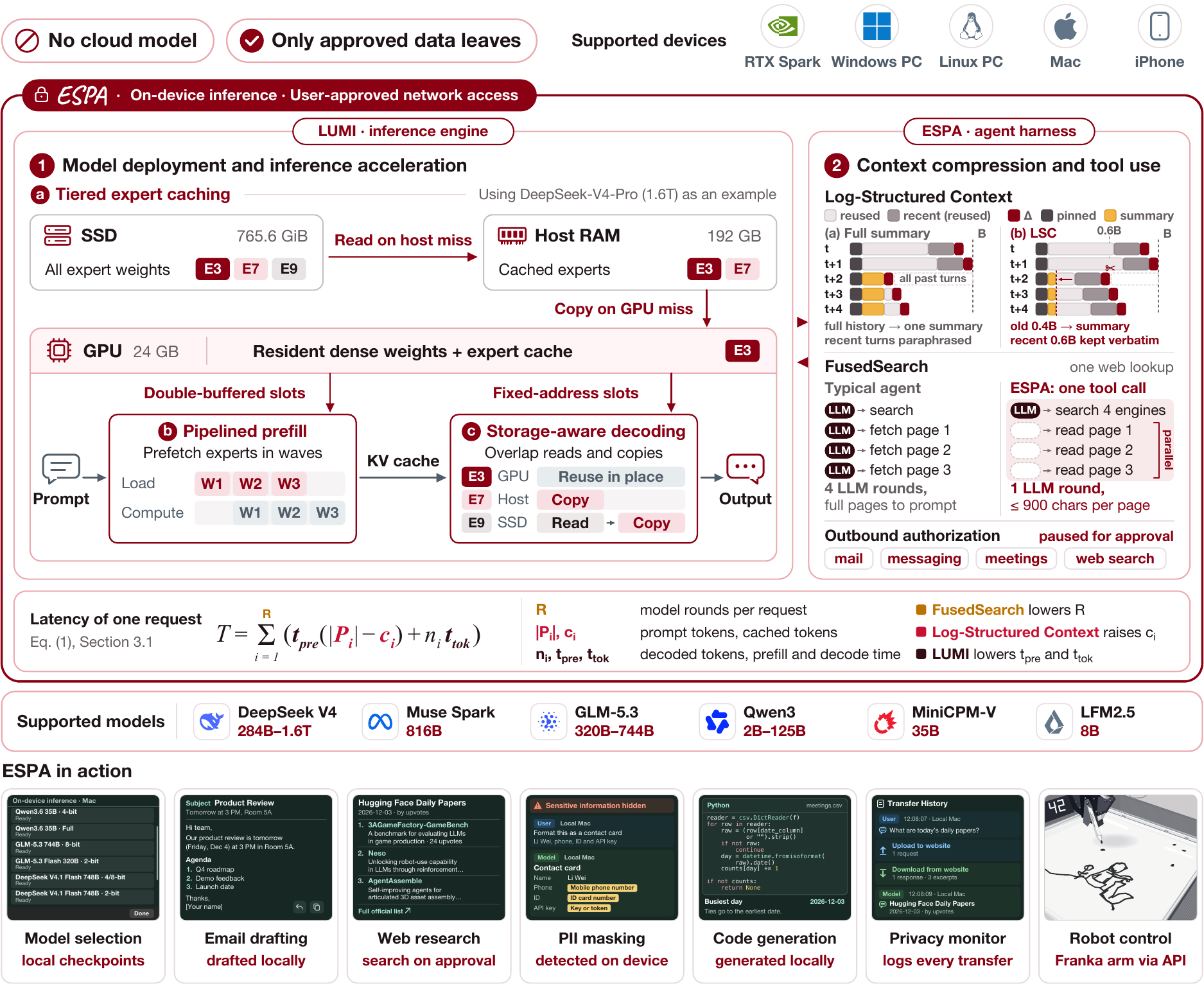}
  \caption{\textbf{Overview of \sys.} Model inference and agent orchestration run on the user's device. Network access requires user approval.
  \textbf{(1)~LUMI.} Figure~\ref{fig:lumi} shows how LUMI coordinates expert caching and data transfers during prefill and decoding. \textbf{(a)}~LUMI stores \proexpertpool{} of routed expert weights on SSD and caches subsets in host and GPU memory. \textbf{(b)}~Pipelined prefill overlaps loading one wave of experts with computation on the preceding wave. \textbf{(c)}~Storage-aware decoding reuses GPU-resident experts (E3) and overlaps copies from host memory (E7) with SSD reads (E9).
  \textbf{(2)~Agent harness}, contrasted with conventional designs (left columns). Log-Structured Context keeps the conversation as an append-only log with the system prompt and first turn pinned. Once the history reaches its budget $B$, a whole-history summary (a) replaces every earlier turn, including the recent rounds on which the current task depends, with a model-written paraphrase, whereas LSC (b) condenses only the oldest $0.4B$ into a summary of at most 500 words, keeps the most recent $0.6B$ verbatim, and relocates its KV state ($\leftarrow$) instead of prefilling it again (Section~\ref{sec:lsc}; cost modeled in Figure~\ref{fig:lscmodel}). FusedSearch performs query dispatch, page reading and passage selection within one tool call and returns at most 900 characters per page; outbound authorization holds each network action until the user approves it.
  The lower panels show the latency of one request (Equation~\ref{eq:cost}), supported model families and vector illustrations of seven assistant tasks.}
  \label{fig:teaser}
\end{figure}

\section{Introduction}
\label{sec:intro}

Personal AI assistants built on large language models (LLMs) manage email, meetings, calendars, messaging and information retrieval on behalf of their users~\citep{li2024personal}, and substantially enhance individual productivity. To do so they need continuous access to the most sensitive data on a device, yet most of them rely on cloud-based inference, which exposes this data to the model provider on every request. Open-source assistants such as OpenClaw~\citep{openclaw} orchestrate tasks locally but still delegate reasoning to a remote API or to a small local model. Executing a frontier model on the device itself would remove the provider from the trust boundary, but frontier open-weight models have grown into trillion-parameter mixture-of-experts (MoE) architectures. The routed experts of DeepSeek-V4-Pro (1.6T parameters, 49B active per token)~\citep{deepseekv4pro} alone occupy 765.6\,GiB in native 4-bit format, more than 30$\times$ the GPU memory of a high-end laptop and nearly 4$\times$ its combined GPU and host memory.

Our key insight is that, in this out-of-memory regime, on-device intelligence becomes bound by data movement rather than computation, and that this movement is largely redundant and arises at three levels of the stack. In \emph{model inference}, every generated token fetches experts from storage, a cache that is not organized across tiers re-reads experts it has just evicted, and storage reads account for about half of the per-token latency on a laptop. In \emph{context processing}, a model that streams its weights incurs a substantial cost for every prefilled token, yet any change to the prompt prefix, such as replacing earlier turns with a summary, discards the KV cache of the previous turn and forces the entire history to be prefilled again. In \emph{tool execution}, every tool round re-processes the accumulated context, and a web lookup, the most frequent tool use of an assistant, takes one round to search and one more for every page read.

\begin{figure}[t]
  \centering
  \includegraphics[width=\linewidth]{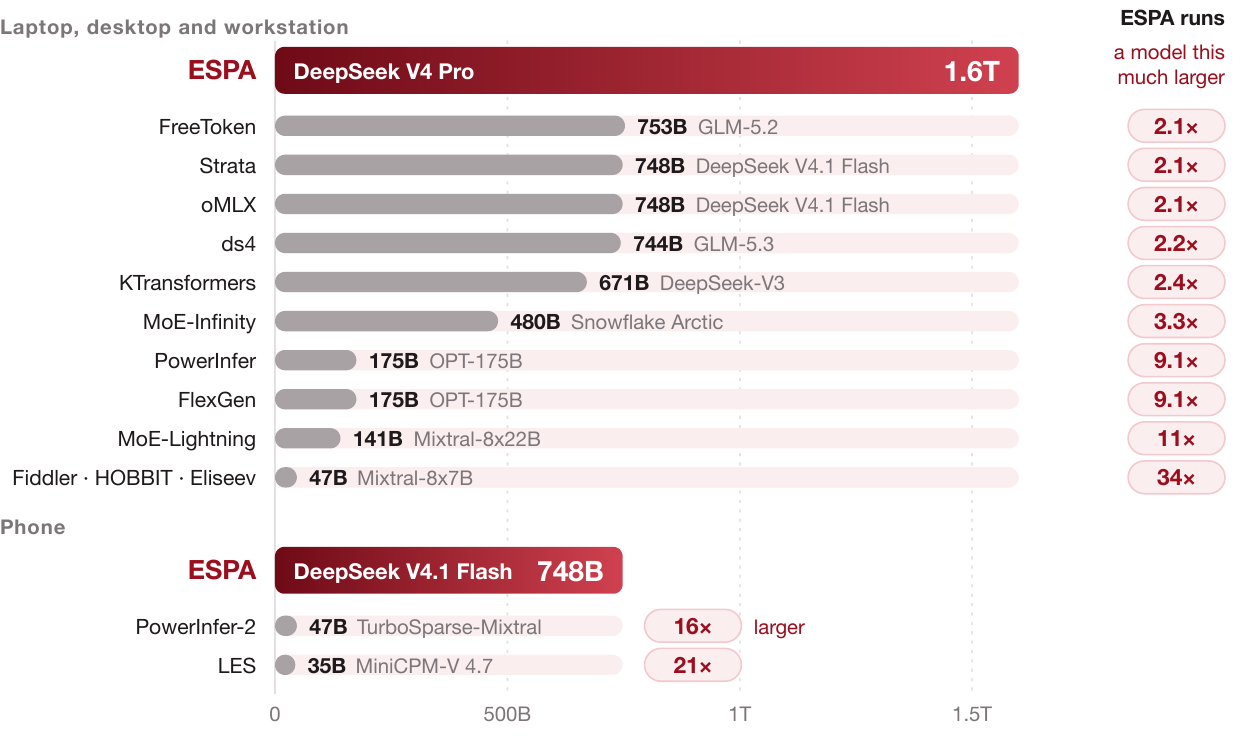}
  \caption{\textbf{Largest model run by local inference systems.} Each bar is the largest model that the system reports running in its paper or documentation, or the largest checkpoint that it runs on our MacBook Pro (Strata, oMLX and ds4; Table~\ref{tab:mac}): FreeToken~\citep{freetoken}, Strata~\citep{strata}, oMLX~\citep{omlx}, ds4~\citep{ds4}, KTransformers~\citep{ktransformers}, MoE-Infinity~\citep{moeinfinity}, PowerInfer~\citep{powerinfer}, FlexGen~\citep{flexgen}, MoE-Lightning~\citep{moelightning}, Fiddler~\citep{fiddler}, HOBBIT~\citep{hobbit}, Eliseev and Mazur~\citep{eliseev2023}, PowerInfer-2~\citep{powerinfer2} and LES~\citep{les}. The right column gives how many times larger the model that ESPA runs is. Hardware differs across systems; KTransformers, for example, pairs a 24\,GB GPU with 382\,GB of host memory. Linear scale.}
  \label{fig:position}
\end{figure}

Existing systems eliminate redundant movement at most at one of these levels. Runtimes~\citep{llamacpp,mlx} assume that the model fits in memory, and MoE offloading systems~\citep{eliseev2023,edgemoe,moeinfinity,fiddler,hobbit,ktransformers} that the expert pool fits in host memory; their central techniques lose their effectiveness once experts spill onto storage. Context management in agent frameworks~\citep{memgpt,codex,llmlingua2,agentfold} rewrites the prompt to fit the window, and agentic search~\citep{webgpt,searchr1,webthinker} spends one round per page. Both operations are inexpensive under cloud inference but costly on a local model.

Motivated by this observation, we present ESPA (Efficient and Secure Personal Assistant), a personal assistant that runs frontier MoE models entirely on consumer devices. ESPA is built on a unified principle: \emph{eliminate redundant data movement, so that data crosses each slow boundary at most once and is reused thereafter, while restricting external interactions to operations that the user authorizes}. Three components realize the efficiency half of this principle, one at each level (Figure~\ref{fig:teaser}). \textbf{LUMI} (Local Ultra-large Model Inference) is a hierarchical expert caching engine: it treats storage, host memory and GPU memory as one inclusive cache over MoE experts and hides the remaining transfers behind unavoidable storage reads, which yields bit-exact inference beyond device memory. \textbf{Log-Structured Context} (LSC) enables incremental context reuse by managing the conversation as an append-only log: new content is only appended, old history is trimmed rarely and in large steps, and an input that exceeds the window is shortened by extracting its relevant sentences rather than rewriting it, so that each turn prefills only the tokens it appends. \textbf{FusedSearch} consolidates the multi-round search, fetch and read chain of a web lookup into a single deadline-bounded tool call, in the same spirit as kernel fusion. The security half follows from keeping inference on the device, which reduces security to controlling what enters and leaves the context: segments are typed by provenance, credentials never enter the prompt, and every outbound action requires the user's approval. Our contributions are:
\begin{itemize}
  \item \leadin{LUMI, a hierarchical expert caching engine for bit-exact inference beyond memory}. We design an inclusive three-tier expert cache with overlapped transfers and per-layer graph capture over native low-bit weights, and show that prior offloading techniques do not transfer beyond memory. LUMI serves models 2.1$\times$ larger on a laptop (1.6T) and 16$\times$ larger on a phone (748B) than prior local systems (Figure~\ref{fig:position}), decodes up to 15$\times$ faster than oMLX and 26\% faster than LES on identical hardware, and is bit-exact in its lossless configuration.
  \item \leadin{Log-Structured Context, incremental context reuse for local agents}. We formalize the append-only invariant that cross-turn KV reuse requires, show that hysteretic trimming bounds amortized prefill per turn by $\Delta/(1-\rho)$ independently of the window size, and add extractive folding, provenance typing and portable Context Capsules. LSC doubles the rate of prefix-preserving turns in a 4K window, reduces follow-up time-to-first-token from 3\,s to below 0.1\,s, and reduces it from 84.3\,s to 5.0\,s on a 214K-token input while preserving answer correctness.
  \item \leadin{FusedSearch, multi-round retrieval in one bounded operation}. We model the cost of a lookup on a local model and fuse parallel querying, reading and passage selection into one deadline-bounded call. Over 20 lookups, FusedSearch replaces several tool calls with one, returns 6.3$\times$ less text, and finishes in a median of 6.8\,s instead of 12.4\,s, with every request approved and logged with the bytes it sends and receives.
\end{itemize}

\section{Related Work}
\label{sec:related}

\paragraph{Personal assistants.} LLM-based assistants act across a user's devices and applications~\citep{li2024personal}: AutoDroid~\citep{autodroid} automates Android applications, ReAct~\citep{react} interleaves reasoning with tool calls, and MemGPT~\citep{memgpt} manages memory outside the context window. Most such assistants rely on cloud inference, which exposes the user's data to the model provider. OpenClaw~\citep{openclaw} orchestrates tasks locally but relies on a cloud API or a small model. ESPA runs a frontier-scale model, its memory and the conversation on the device, and builds its agent loop on OpenCode~\citep{opencode}.

\paragraph{Local and offloaded inference.} llama.cpp~\citep{llamacpp} and MLX~\citep{mlx} run models that fit in memory, while FlexGen~\citep{flexgen}, LLM in a Flash~\citep{llminaflash} and PowerInfer~\citep{powerinfer,powerinfer2} offload or stream dense weights. For MoE models, prior systems prefetch experts to the GPU~\citep{eliseev2023,edgemoe,pregated,promoe,moeinfinity}, execute some experts on the CPU~\citep{fiddler,ktransformers,moelightning} or substitute lower-precision experts on misses~\citep{hobbit}, and Strata~\citep{strata}, ds4~\citep{ds4}, oMLX~\citep{omlx} and LES~\citep{les} run frontier checkpoints on personal hardware. Most assume that the expert pool fits in host memory. LUMI builds on FreeToken~\citep{freetoken}, integrates LES in its iPhone backend, and targets expert pools several times larger than host memory.

\paragraph{Context management.} LLMLingua~\citep{llmlingua,llmlingua2} prunes tokens with a small model, AgentFold~\citep{agentfold} trains the model to fold its own history, Codex~\citep{codex} summarizes earlier turns, and \citet{complexitytrap} find observation masking as effective as summarization. 
Multi-Ratio ConceptMoE~\citep{fu2026conceptmoe} varies the compute of one shared MoE model across turns, so that switching budgets does not require rebuilding the history state.
Prefix caching in vLLM~\citep{vllm} and SGLang~\citep{sglang}, Prompt Cache~\citep{promptcache}, CacheGen~\citep{cachegen} and CacheBlend~\citep{cacheblend} reuse computation across requests. Compaction rewrites the prompt and invalidates cached prefixes, whereas caching takes the prompt as given; Log-Structured Context makes the two compatible by keeping every prompt an append-only extension of its predecessor and folding overflow by extraction.

\paragraph{Web search for agents.} WebGPT~\citep{webgpt} and ReAct formulate search and page reading as actions in a reasoning loop, Toolformer~\citep{toolformer}, Search-R1~\citep{searchr1} and WebThinker~\citep{webthinker} train models to invoke search, MindSearch~\citep{mindsearch} plans parallel queries, and LLMCompiler~\citep{llmcompiler}, CodeAct~\citep{codeact} and PyRUA-Lean~\citep{si2026fewer} reduce sequential calls; PyRUA-Lean composes primitives into code cells that return only the observations the agent requests, which reduces the LLM calls of robot agents by 49\% and their input tokens by 65\%.
These approaches assume cloud inference, where a round is inexpensive; on a local model each round re-processes the context, which motivates FusedSearch to fuse reading and passage selection into the search call itself.

\paragraph{Agent security.} Indirect prompt injection lets untrusted content hijack an agent~\citep{greshake2023}, as measured by InjecAgent~\citep{injecagent} and AgentDojo~\citep{agentdojo}. Spotlighting~\citep{spotlighting} delimits untrusted input, CaMeL~\citep{camel} isolates untrusted data from a privileged planner, and AirGapAgent~\citep{airgapagent} limits disclosure to what a task requires. These defenses assume a remote provider that observes the full context; ESPA removes the provider from the trust boundary altogether, types every context segment by provenance, and restricts external interactions to operations that the user authorizes.

\section{ESPA Overview}
\label{sec:overview}

ESPA consists of an agent layer and an inference engine, LUMI, which communicate only through a local endpoint compatible with the OpenAI and Anthropic APIs (Figure~\ref{fig:teaser}). The agent layer builds on the OpenCode loop~\citep{opencode}, which schedules tool calls and enforces permissions, and acts in the user's applications. We first formulate the latency of a request and define the redundant data movement within it (Section~\ref{sec:formulation}). We then describe the three components that eliminate this movement in model inference, context processing and tool execution, LUMI (Section~\ref{sec:lumi}), Log-Structured Context (Section~\ref{sec:lsc}) and FusedSearch (Section~\ref{sec:fusedsearch}), and finally the mechanisms that restrict external interactions to user-authorized operations (Section~\ref{sec:security}).

\subsection{Problem Formulation}
\label{sec:formulation}

\paragraph{Latency of a request.} The assistant serves a user request with $R$ model rounds, each of which prefills a prompt and decodes either a reply or a tool call. Let $P_i$ denote the prompt of round $i$, $c_i$ the length of its longest prefix whose KV state is already cached, and $n_i$ the number of decoded tokens. The latency of the request is
\begin{equation}
T = \sum_{i=1}^{R} \Bigl( t_{\text{pre}}\bigl(|P_i| - c_i\bigr) + n_i \, t_{\text{tok}} \Bigr),
\label{eq:cost}
\end{equation}
where $t_{\text{pre}}(\cdot)$ is the time to prefill a given number of tokens and $t_{\text{tok}}$ the time to decode one token. When the routed experts of an MoE model exceed device memory, every term of Equation~\ref{eq:cost} is dominated by data movement.

\paragraph{Redundant data movement.} We call a movement \emph{redundant} if it transfers data that a faster tier already held, or re-processes data whose result was already computed. Each term of Equation~\ref{eq:cost} contains such movement. In $t_{\text{tok}}$, an expert evicted from the GPU or the host cache is read again from a slower tier, often within the same token when the layers compete for one pool. In $t_{\text{pre}}$, a prompt split into chunks re-reads every layer once per chunk, because the host cache cannot retain a whole layer. The term $|P_i| - c_i$ re-prefills history whose KV state was computed in the previous round but invalidated by a rewritten prefix, and every round counted in $R$ re-processes the accumulated context only to fetch one more page. ESPA removes each of these with one component: LUMI eliminates redundant expert transfers from $t_{\text{tok}}$ and $t_{\text{pre}}$; Log-Structured Context reduces $|P_i| - c_i$ to the appended tokens; and FusedSearch reduces $R$ and the text that each round adds to later prompts.

\subsection{LUMI: Hierarchical Expert Caching Beyond Memory}
\label{sec:lumi}

\begin{figure}[t]
  \centering
  \includegraphics[width=\linewidth]{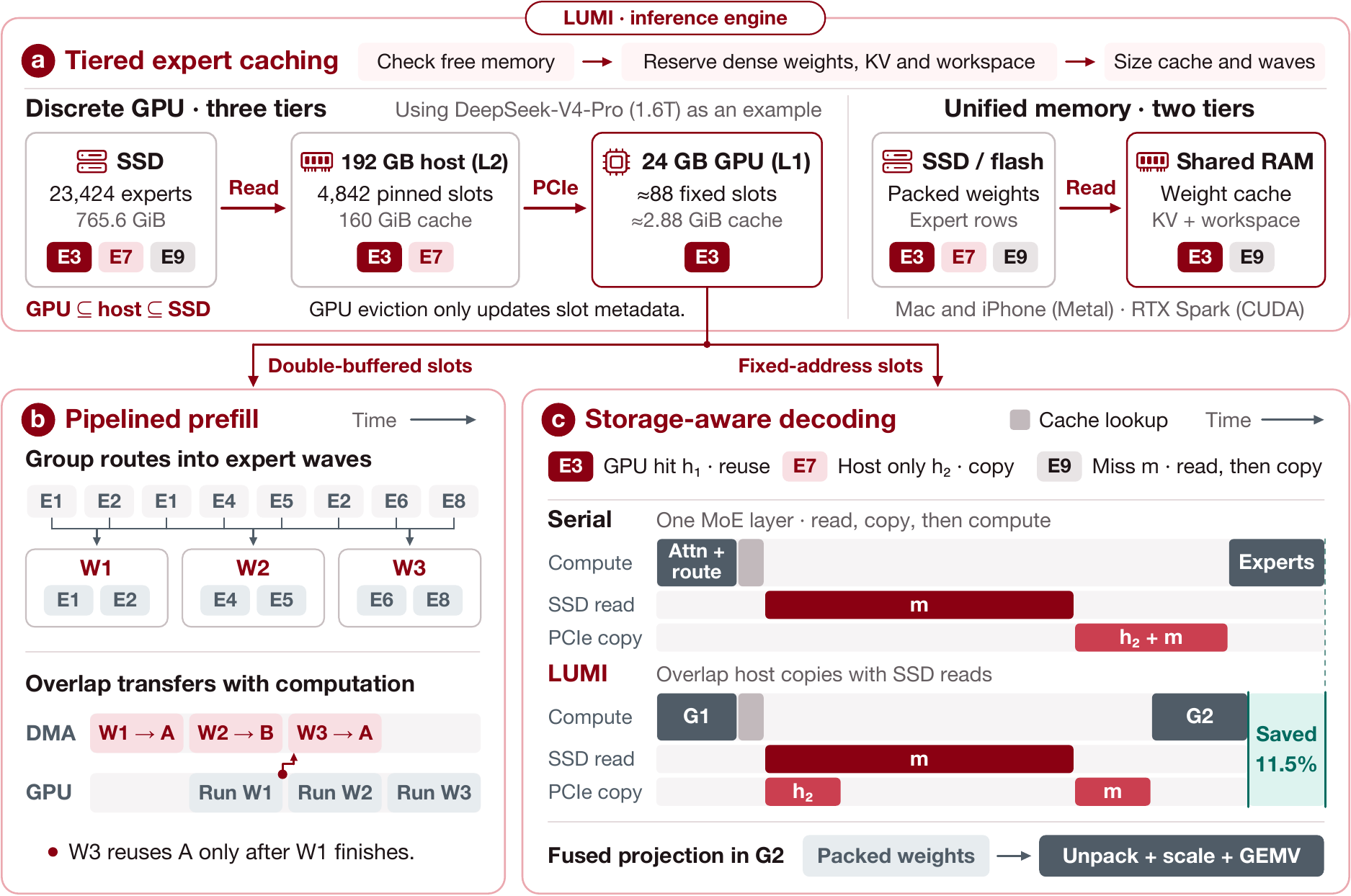}
  \caption{\textbf{Expert placement and execution in LUMI.} Panels~(a)--(c) detail the corresponding mechanisms in the LUMI panel of Figure~\ref{fig:teaser}.
  \textbf{(a)~Tiered expert caching.} On the reference laptop, LUMI caches expert weights in 160\,GiB of pinned host memory (L2) and in fixed GPU slots (L1). Unified-memory devices use a single cache. Panel~(c) follows E3, E7 and E9 through the three-tier hierarchy.
  \textbf{(b)~Pipelined prefill.} LUMI groups token routes by expert and loads successive waves into alternating slot groups A and B. A CUDA event prevents W3 from overwriting A until W1 finishes.
  \textbf{(c)~Storage-aware decoding.} The schematic shows one MoE layer. Between CUDA graph replays for attention and routing (G1) and expert computation (G2), LUMI reuses GPU hits ($h_1$), copies host-only hits ($h_2$) while reading misses ($m$) from SSD, then copies the newly read weights. GEMV denotes matrix--vector multiplication. The shaded interval shows the 11.5\% reduction in per-token latency measured separately for DeepSeek-V4-Pro on an RTX~5090 Laptop GPU. With a 120\,GiB host cache, 88 GPU slots and graph replay disabled, overlapping transfers reduced latency from 1,019.8 to 902.4\,ms per token.}
  \label{fig:lumi}
\end{figure}

LUMI is a hierarchical expert caching engine that exploits a structural asymmetry of MoE models: each layer activates only the top-$K$ routed experts per token~\citep{mixtral,deepseekv3}, so the attention layers, routers, shared experts and embeddings are compact and used by every token, whereas the routed experts hold almost all parameters but are accessed sparsely. In DeepSeek-V4-Pro, the former occupy about 17\,GiB and the 23,424 routed experts 765.6\,GiB. LUMI keeps the dense part resident on the GPU and manages the routed experts as a cache that spans storage, host memory and GPU memory. It builds on FreeToken~\citep{freetoken} and inherits its on-disk format, which preserves the native encoding of every tensor and stores each expert as one contiguous, 4\,KiB-aligned \emph{expert row} (33.47\,MiB in DeepSeek-V4-Pro), the unit of every read, copy and eviction. Figure~\ref{fig:lumi} expands the LUMI panel of Figure~\ref{fig:teaser}, showing how tiered expert caching~(a) supports pipelined prefill~(b) and storage-aware decoding~(c).

\paragraph{Inclusive three-tier cache.} Storage holds the full model and is read with direct I/O through batched \texttt{io\_uring} requests. Host memory holds pinned slots of one expert row each; a 160\,GiB pool holds 4,842 experts, or 20.7\% of the model. GPU memory holds 85 to 110 fixed-address slots on a 24\,GB device, from which expert kernels read directly. The hierarchy is \emph{inclusive}, GPU $\subseteq$ host $\subseteq$ storage. Because weights are read-only, a GPU eviction is a metadata update, the evicted expert remains one PCIe transfer away, and the deadlock of non-inclusive designs, in which the GPU pins more distinct experts than the host can back, cannot occur (Appendix~\ref{app:lumi-inclusion}). Since a token visits 366 experts across 61 layers, a flat LRU pool lets each layer evict experts that another layer needs next; LUMI therefore reserves one \emph{anchor} slot per layer for that layer's most frequently used expert. Slot addresses never change during execution, which enables the graph capture described below.

\paragraph{Storage-aware decoding.} For each layer, the $K$ routed experts divide into $h_1$ GPU hits, $h_2$ host-only hits and $m$ storage misses. With row size $b$, storage bandwidth $B_{\text{ssd}}$ and host-to-device bandwidth $B_{\text{h2d}}$, serial movement takes $mb/B_{\text{ssd}} + (h_2{+}m)\,b/B_{\text{h2d}}$. The host-only hits depend neither on the storage read nor on its link, so LUMI issues their copies before waiting for storage, which reduces the movement time to
\begin{equation}
t_{\text{move}} = \max\!\left(\frac{mb}{B_{\text{ssd}}},\; \frac{h_2 b}{B_{\text{h2d}}}\right) + \frac{mb}{B_{\text{h2d}}}.
\label{eq:overlap}
\end{equation}
Since only the order of transfers changes, outputs are unaffected. The remaining overhead is host dispatch, about 12,000 kernel launches per token. LUMI splits each layer at the movement boundary into an attention-and-routing region and an expert region, which exchange expert identifiers and slot indices through fixed buffers, captures all 122 regions as CUDA graphs once at load time (7.4\,s), and replays them for every token.

\paragraph{Prefill and low-bit execution.} The host cache cannot retain an entire layer across prompt chunks, so reading whole layers during prefill would read each layer once per chunk. LUMI instead prefills in \emph{waves} sized to the GPU pool, reading only the experts that each chunk routes to and prefetching the next wave during computation. Its kernels compute directly on packed FP4, FP8, NVFP4 and GGUF weights down to 2.00 bits per weight. Metal backends serve Apple silicon and the iPhone, where LUMI integrates LES~\citep{les} (Appendix~\ref{app:lumi}). Table~\ref{tab:lumi-design} contrasts these choices with prior offloading designs.

\begin{table}[t]
\centering\small
\caption{Design choices of prior MoE offloading systems, which prefetch experts~\citep{eliseev2023,edgemoe,promoe,moeinfinity}, execute experts on the CPU~\citep{fiddler,ktransformers} or substitute lower-precision copies~\citep{hobbit}, and of LUMI. Prior systems target expert pools that fit in host memory; Section~\ref{sec:exp-fidelity} shows why the choices on the left do not carry over once experts spill onto storage.}
\label{tab:lumi-design}
\begin{tabular}{@{}p{0.18\linewidth}p{0.38\linewidth}p{0.38\linewidth}@{}}
\toprule
 & Prior offloading systems & LUMI \\
\midrule
Cache relation & independent GPU and host caches & inclusive: GPU $\subseteq$ host $\subseteq$ storage \\
Look-ahead & speculative prefetching & none; transfers overlapped with reads \\
Expert compute & partly on the CPU & GPU only \\
Replacement & LRU or activation-aware & LRU with one anchor slot per layer \\
Precision on a miss & lower-precision copy & checkpoint precision \\
Host dispatch & eager per-kernel launch & two captured graphs per layer \\
\bottomrule
\end{tabular}
\end{table}

\subsection{Log-Structured Context: Incremental Context Reuse}
\label{sec:lsc}

A local model can reuse its KV cache only up to the first token at which a new prompt differs from the previous one: every token before that point is reused, and every token after it is prefilled again. If the prompt of turn $t+1$ extends the prompt of turn $t$ exactly, only the newly appended tokens are prefilled; if a single byte near the beginning changes, the entire history is prefilled again. Agent frameworks commonly break this property in three ways, none of which changes the meaning of the prompt: they serialize earlier replies again in a slightly different form; they remove a small amount of old history on every turn once the window is full, as Ollama does by default~\citep{ollama} and as LangChain's message trimming implements~\citep{langchain}; and they replace the history or long inputs with model-written summaries, as coding agents do~\citep{codex}. Log-Structured Context (LSC) avoids the first two and limits the third. Following the design of log-structured storage~\citep{lfs}, it manages the conversation as an append-only log: new content is only appended, space is reclaimed by infrequent trimming, and every prompt is a view of the log. In terms of Equation~\ref{eq:cost}, LSC maximizes the cached prefix $c_i$, so that each turn prefills only the tokens that it appends.

\paragraph{Append-only invariant and byte-exact replay.} Let $P_t$ be the prompt of turn $t$, $r_t$ the reply, and $u_{t+1}$ the user message and tool results that follow. The KV cache of turn $t$ can be reused in full if and only if $P_{t+1} = P_t \,\|\, r_t \,\|\, u_{t+1}$ holds byte for byte, in which case only $|u_{t+1}|$ tokens are prefilled. A typical violation arises when the framework parses a tool call from a reply and later serializes it again: the result is semantically identical but may differ in whitespace, field order or escaping. LSC therefore stores each reply exactly as generated and replays these bytes in later prompts, and it renders volatile fields such as timestamps once and stores the result. For reasoning models whose chat templates remove the thinking segment of earlier replies, the prefix ends at the previous reply, and each turn additionally prefills that reply. The runtimes retain the matching state: the Metal server resumes from the KV cache saved at the last turn boundary, and the DeepSeek-V4.1-Flash runtime keeps the model loaded between replies and processes only new tokens.

\paragraph{Cost model.} Let $p$ and $d$ be the prefill and decode throughput of the engine. A turn that prefills $x$ tokens and decodes $y$ tokens before it can answer has a time to first token of $\tau(x,y) = x/p + y/d$; a turn that only appends $\Delta$ tokens costs $\tau_0 = \Delta/p$. Once the history reaches its budget $B$, the context must be reduced, and the policies differ in the turn that reduces it:
\begin{equation}
\begin{aligned}
T_{\mathrm{trim}} &= \tau(B,\,0), &\qquad T_{\mathrm{sum}} &= \tau(S+\Delta,\; S),\\
T_{\mathrm{LSC}} &= \tau(S_\rho+\rho B+\Delta,\; S_\rho), &\qquad T_{\mathrm{rel}} &= \tau(S_\rho+w+\Delta,\; S_\rho).
\end{aligned}
\label{eq:compaction}
\end{equation}
Per-request trimming pays $T_{\mathrm{trim}}$ on every turn. A whole-history summary of $S$ tokens is decoded from the cached history and prefilled at the start of the new prompt, and the cycle lasts $n_{\mathrm{sum}} = (B-S)/\Delta$ turns; if earlier replies are re-serialized, the summarization request first prefills the whole history, adding $B/p$. LSC summarizes only the removed $(1-\rho)B$ tokens into $S_\rho \ll S$ tokens, its cycle lasts $n = (1-\rho)B/\Delta$ turns, and it either prefills the retained $\rho B$ tokens again ($T_{\mathrm{LSC}}$) or relocates their KV state and prefills only $w \le 259$ boundary tokens ($T_{\mathrm{rel}}$). The average time to first token over a cycle of $n$ turns is $\tau_0 + (T - \tau_0)/n$.

\paragraph{Hysteretic trimming.} When the history exceeds its budget $B$, part of it must be removed, and each removal breaks the prefix once. A common policy, the default of Ollama~\citep{ollama} and of LangChain's \texttt{trim\_messages}~\citep{langchain}, removes just enough old history on each request; once the window is full, this shifts the start of the prompt, and thus breaks the prefix, on every turn. LSC instead trims rarely and in large steps: it removes the oldest complete rounds, always keeping the user's first message, until the history falls to $\rho B$ with $\rho = 0.6$ (Equation~\ref{eq:rho}), and then keeps this cut point fixed while the history grows back to $B$. Because a model that no longer sees earlier rounds may repeat actions that it has already completed, the model condenses the removed rounds, including their tool steps, into a summary of at most 500 words, which takes their place in the prompt. The context shift of llama.cpp~\citep{llamacpp} also trims in one large step and shifts the retained KV entries in place, but it cuts at token positions, which can separate a tool call from its result, and discards the removed text; LSC cuts only at round boundaries and condenses what it removes.

\begin{proposition}
\label{prop:amortized}
Assume that each turn appends $\Delta \ll B$ tokens and that the runtime retains the KV cache of the previous turn. Under hysteretic trimming, the prefix is broken once every $n = (1-\rho)B/\Delta$ turns, and the amortized number of prefilled tokens per turn is $\Delta/(1-\rho)$, independent of $B$. Under per-request trimming with a full window, every turn breaks the prefix and prefills about $B$ tokens.
\end{proposition}
\begin{proof}[Proof sketch]\renewcommand{\qedsymbol}{}
After a cut, the history holds $\rho B$ tokens and grows by $\Delta$ per turn, so it reaches $B$ after $n$ turns. Within this cycle, LSC prefills $\rho B$ tokens once and $\Delta$ tokens on each remaining turn, $B$ tokens in total, or $B/n = \Delta/(1-\rho)$ per turn.
\end{proof}

\paragraph{Choice of $\rho$.} The cut fraction trades prefill against retained history. Within a trimming cycle the history grows linearly from $\rho B$ to $B$, so the model sees on average a fraction $u(\rho) = (1+\rho)/2$ of its budget, which we call the \emph{utilization}.

\begin{proposition}[Cost--utilization trade-off]
\label{prop:tradeoff}
Under the assumptions of Proposition~\ref{prop:amortized}, the amortized prefill per turn $C$ and the utilization $u$ of hysteretic trimming satisfy
\begin{equation}
C\,(1-u) = \frac{\Delta}{2}
\label{eq:tradeoff}
\end{equation}
for every cut fraction $\rho$. Consequently, the cut fraction that minimizes $C$ subject to a utilization target $u \ge \theta$ is unique,
\begin{equation}
\rho^{*} = 2\theta - 1, \qquad C^{*} = \frac{\Delta}{2(1-\theta)},
\label{eq:rho}
\end{equation}
and it also minimizes the weighted cost $1/(1-\rho) + \mu\,(1-\rho)$ for $\mu = 1/\bigl(4(1-\theta)^2\bigr)$.
\end{proposition}
Equation~\ref{eq:tradeoff} has the same hyperbolic dependence on utilization as the cleaning cost of log-structured file systems~\citep{lfs}: each additional share of the window that the model is allowed to see raises the amortized prefill along a fixed curve, on which $\rho$ only selects a point. The optimum depends on neither the budget $B$ nor the growth $\Delta$, so one value serves every window size. We target a utilization of $\theta = 0.8$, which gives $\rho^{*} = 0.6$ and an amortized prefill of $2.5\Delta$ (proof in Appendix~\ref{app:context}). A whole-history summary lies at the end $\rho \to 0$ of this curve: it prefills the least, about $\Delta$ per turn, but lowers the utilization to about $1/2$, because after each summary the model sees no earlier turn verbatim, including the most recent rounds on which the next action usually depends.

\paragraph{Relocating the retained KV state.} Prefilling the retained $\rho B$ tokens again is what makes a cut expensive at large budgets. In attention with rotary position embeddings, position enters a cached key only through a rotation of its positional dimensions, $k_q = R(q\theta)\,k$, so a token that moves from position $q$ to $q-s$ after $s$ earlier tokens are removed has the key $R(-s\theta)\,k_q = k_{q-s}$, and its value is unchanged. LSC can therefore relocate the retained KV state instead of prefilling it: it moves the entries and rotates their positional dimensions, which costs a pass over the cache rather than a forward pass. DeepSeek-V4-Pro caches, per layer, a sliding window of 128 tokens and compressed entries that each pool 4 or 128 tokens; LSC pads the summary that replaces the removed rounds so that $s$ is a multiple of 128, which preserves the block boundaries and the ring-buffer indices, and computes again only the compressed blocks that span the cut, at most $w = 259$ tokens. Relocation is approximate: the retained entries were computed while attending to the removed tokens, which a relocated cache still reflects, and the keys of the sparse-attention indexer are quantized again after the rotation. It applies to attention with rotary embeddings; 
layers with recurrent or linear-attention state~\citep{zhang2026mhla} keep no per-token entries and must be prefilled again.
We model the cost of relocation below; its effect on output quality remains to be evaluated.

\begin{figure}[t]
  \centering
  \includegraphics[width=\linewidth]{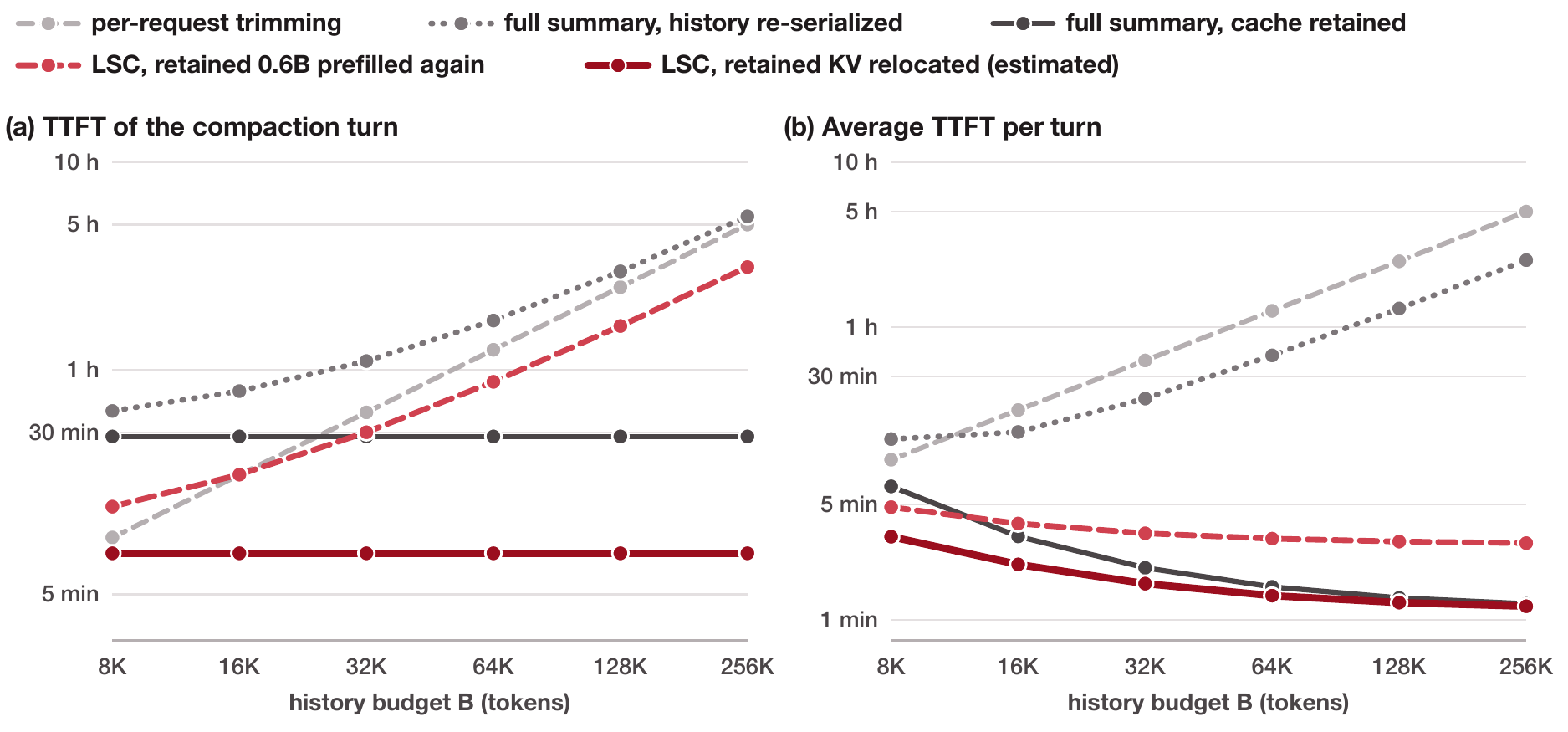}
  \caption{\textbf{Estimated cost of context compaction on DeepSeek-V4-Pro}, from the cost model of Section~\ref{sec:lsc} (Equation~\ref{eq:compaction}) with LUMI's throughput on the reference laptop ($p = 14.55$ and $d = 2.07$ tokens/s), $\Delta = 1{,}000$ tokens per turn, summaries of $S = 3{,}000$ and $S_\rho = 700$ tokens, and $\rho = 0.6$. (a)~Time to first token of the turn that reduces the context. (b)~Average time to first token per turn over a compaction cycle. Relocation of the retained KV state is modeled, not measured.}
  \label{fig:lscmodel}
\end{figure}

\begin{proposition}[Relocated compaction]
\label{prop:relocation}
Under the cost model of Equation~\ref{eq:compaction}, relocation makes the cut faster than a whole-history summary, $T_{\mathrm{rel}} < T_{\mathrm{sum}}$, whenever $S_\rho\,(1/d + 1/p) + w/p < S\,(1/d + 1/p)$, independently of $B$. Its amortized latency above $\tau_0$, $E = (T_{\mathrm{rel}} - \tau_0)/n$, and its utilization satisfy
\begin{equation}
E\,(1-u) = \frac{\Delta}{2B}\Bigl(\frac{S_\rho}{d} + \frac{S_\rho + w}{p}\Bigr),
\label{eq:reloc}
\end{equation}
so the cost of retaining a larger share of the history falls as $1/B$, and, neglecting $w$, the average time to first token is below that of a whole-history summary whenever $S_\rho/(1-\rho) < S\,B/(B-S)$, approximately $S_\rho < (1-\rho)\,S$.
\end{proposition}
\begin{proof}[Proof sketch]\renewcommand{\qedsymbol}{}
The first condition compares the two expressions of Equation~\ref{eq:compaction}. With $n = (1-\rho)B/\Delta$ and $1-u = (1-\rho)/2$, the factor $1-\rho$ cancels in $E\,(1-u)$. The last condition compares $(T-\tau_0)/n$ of the two policies.
\end{proof}
Figure~\ref{fig:lscmodel} evaluates this model for DeepSeek-V4-Pro with the throughput measured on the reference laptop. If the retained $0.6B$ is prefilled again, a cut of LSC takes longer than a whole-history summary beyond $B \approx 30$K tokens and about 3 hours at $B = 256$K. With relocation, a cut takes about 8 minutes at every budget, against about 29 minutes for a whole-history summary, the average time to first token is the lowest of all policies, and the model sees on average 80\% of its budget verbatim instead of about half.

\paragraph{Extractive folding.} A single input, such as a long document, can exceed the window on its own. In this case LUMI shortens the prompt inside the engine, while the log itself remains unchanged. A prompt that occupies at most 80\% of the window is used as is. Otherwise, the engine evaluates progressively shorter versions until one fits within 60\%: it first shortens earlier messages, then condenses completed rounds into excerpts, and shortens the current message only as a last resort. Shortening is \emph{extractive}. The beginning and end of a text are kept; from the remainder, the engine selects the sentences most related to the latest question, scored by inverse-frequency-weighted word overlap with a preference for unique sentences and sentences that contain numbers, and emits them in their original order. Every token of the shortened text therefore appears verbatim in the log and retains its origin, whereas a generated summary would mix trusted and untrusted text. System instructions, media and tool call--result pairs are never altered, and a reply that exceeds the window continues in the same output stream (Appendix~\ref{app:context-eval}).

\paragraph{Provenance and Context Capsules.} Each log segment records its origin: user, assistant, tool, recalled memory, web content or fold. Section~\ref{sec:security} uses this record to prevent untrusted text from steering the agent. Because the log is self-contained, a conversation together with its documents and images can be exported as a \emph{Context Capsule}, a self-describing JSON file.

\subsection{FusedSearch: Retrieval in One Bounded Operation}
\label{sec:fusedsearch}

FusedSearch consolidates the multi-round retrieval of a web lookup into a single bounded operation, which reduces the number of rounds $R$ in Equation~\ref{eq:cost} and the text that these rounds add to later prompts. In a standard agent loop, a web lookup that reads $k$ pages takes $R = 1 + k$ rounds, one search and one fetch per page. Round $i$ decodes a tool call and prefills the text $x_i$ that the call returns, and this text persists in every later prompt, so the cost of a lookup is
\begin{equation}
C_{\text{lookup}} = \sum_{i=1}^{R} \bigl( t_{\text{dec}} + t_{\text{pre}}(|x_i|) \bigr),
\label{eq:lookup}
\end{equation}
where $t_{\text{dec}}$ is the time to decode a tool call. A fetched page can contain tens of thousands of characters, so both $R$ and $\sum_i |x_i|$ dominate this cost. 
FusedSearch executes the entire search, fetch and read chain within one tool call, analogously to fusing a chain of kernels and to the code-composed actions of robot agents~\citep{si2026fewer}, which sets $R = 1$ and bounds the returned text.

\paragraph{Parallel querying under deadlines.} All first-tier sources (Baidu, Bing China, 360 Search and Exa) are queried in parallel. The call returns once every source has answered; after a soft deadline $T_{\text{soft}} = 3$\,s, as soon as two sources have returned enough results; and at a hard deadline $T_{\text{hard}} = 6$\,s, with whatever has arrived. Fallback sources are queried only when fewer than three results remain. Results are interleaved across sources and deduplicated.

\paragraph{In-call reading and passage selection.} The top $k = 3$ pages are read in parallel within a budget $T_{\text{read}} = 3.8$\,s. Boilerplate and link-dominated paragraphs are discarded, the remaining paragraphs are scored by their overlap with the query terms, and at most $L = 900$ characters per page are returned in their original order. A call therefore returns at most $kL$ characters of page text and, whenever the first-tier sources yield at least three results, completes within $T_{\text{hard}} + T_{\text{read}} = 9.8$\,s, independently of the slowest source or page.

\paragraph{Outbound requests.} Because a search sends the query to third parties, every FusedSearch call is an outbound action and passes through the authorization and accounting of Section~\ref{sec:security}; the passages it returns enter the log as untrusted segments.

\subsection{Security by Construction}
\label{sec:security}

\begin{figure}[t]
  \centering
  \includegraphics[width=\linewidth]{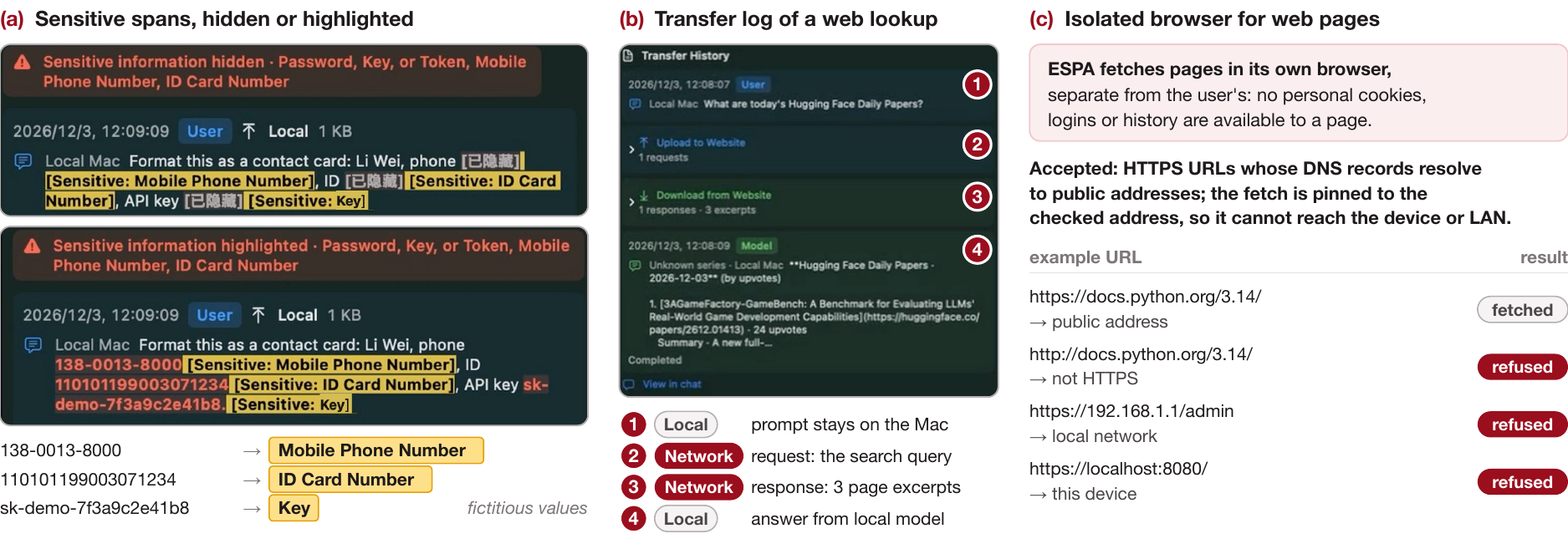}
  \caption{\textbf{Security controls of \sys.} Panels~(a) and~(b) are frames from screen recordings of the macOS client with an on-device model; the Chinese category label is rendered in English. (a)~A message containing a telephone number, an identity number and an API key, all fictitious. The on-device scanner, which covers 31 categories, detects each span; the hidden view replaces the value but retains its category label, and the highlighted view marks the value. (b)~Transfer log of a web lookup, which records each step as local or networked; only the search request and its response traverse the network. (c)~Web pages are retrieved by a browser isolated from the user's own, which admits only HTTPS URLs whose DNS records resolve to public addresses and pins each connection to the verified address, so that neither a page nor model output can reach the device or the local network. The URLs are examples of this rule.}
  \label{fig:safe}
\end{figure}

The second half of ESPA's principle restricts external interactions to operations that the user authorizes. Keeping inference on the device removes the model provider from the trust boundary, so this objective reduces to controlling what enters and what leaves the context. Figure~\ref{fig:safe} shows how these controls appear to the user.

\paragraph{Threat model.} Web pages, search results, documents and recalled memory may contain injected instructions. We assume that the host operating system and the ESPA process are not compromised and that the user reads an approval request before granting it. The objective is that user data leaves the device only through actions the user approves, and that untrusted content can inform an answer but cannot authorize an action.

\paragraph{Provenance-typed context.} Using the origin recorded for every segment of the log (Section~\ref{sec:lsc}), segments from tools, recalled memory and the web enter the prompt inside escaped delimiters that mark them as data~\citep{greshake2023,spotlighting}, and chat-template control markers in any text are neutralized, so that retrieved content cannot alter the structure of the prompt. Extractive folding preserves these boundaries, since every folded token keeps the origin of the segment it came from.

\paragraph{Out-of-band credentials.} A password that the user provides for an action is held in a per-conversation vault for at most two hours and supplied by the tool at execution time, so the model never observes it and cannot leak it into a reply or a tool argument. An on-device scanner additionally flags 31 categories of sensitive data, such as identity numbers and API keys, in conversation text and in outbound previews.

\paragraph{Authorized and logged outbound actions.} Local actions run immediately or after a brief confirmation, whereas every action that crosses the network, such as sending an email or issuing a search, pauses and shows its destination and payload for approval, once or for the workspace. On supported paths, ESPA executes the exact arguments that the user approved rather than regenerating them. Web pages are opened in a browser isolated from the user's own, which accepts only HTTPS URLs that resolve to public addresses and pins each fetch to the checked address, so that a page cannot reach the device or the local network (Figure~\ref{fig:safe}c); every request is logged with the number of bytes sent and received; and an action is reported as completed only after the application returns a receipt (Appendix~\ref{app:controls}).

\section{Experiments}
\label{sec:exp}

Our central question is whether eliminating redundant data movement makes frontier-scale models practical on consumer devices. We hold the hardware, the checkpoints and the workloads fixed, compare each component of ESPA with the strongest available alternative, and test three hypotheses (H), one for each level of the stack:
\begin{itemize}[leftmargin=1.6em,itemsep=1pt,topsep=2pt]
  \item \textbf{H1} (model inference): LUMI serves models several times larger than device memory and, on identical hardware, decodes at least as fast as the strongest existing runtime without changing the output of the model (Sections~\ref{sec:exp-scale} and~\ref{sec:exp-fidelity}).
  \item \textbf{H2} (context processing): Log-Structured Context lets follow-up turns reuse the KV cache of the previous turn and handles inputs beyond the window without losing the answer (Section~\ref{sec:exp-context}).
  \item \textbf{H3} (tool execution): FusedSearch completes a web lookup in one bounded call, with fewer model rounds, less returned text and lower latency than a search-then-fetch loop (Section~\ref{sec:exp-search}).
\end{itemize}
Table~\ref{tab:main} summarizes the results; all three hypotheses hold.

\begin{table}[t]
\centering\footnotesize
\setlength{\tabcolsep}{4pt}
\caption{Main results. Each row compares ESPA with the strongest available alternative on identical hardware, except the two model-scale rows, which compare with the largest model that prior local systems report. Bold: ESPA. Details in Sections~\ref{sec:exp-scale}--\ref{sec:exp-search}.}
\label{tab:main}
\begin{tabular}{@{}llrrr@{}}
\toprule
Level & Metric & Baseline & ESPA & Change \\
\midrule
Inference & Largest model, laptop or workstation & 753B (FreeToken) & \textbf{1.6T} & 2.1$\times$ \\
 & Largest model, phone & 47B (PowerInfer-2) & \textbf{748B} & 16$\times$ \\
 & Decode, DeepSeek-V4.1-Flash FP8, MacBook Pro (tokens/s) & 0.55 (oMLX) & \textbf{8.30} & 15.1$\times$ \\
 & Decode, MiniCPM-V 4.7, iPhone (tokens/s) & 9.28 (LES) & \textbf{11.66} & 1.26$\times$ \\
\midrule
Context & Follow-up TTFT, Qwen3.6, MacBook Pro (s) & $\approx$3 (no reuse) & \textbf{0.05--0.08} & $-$97\% \\
 & TTFT, 214,724-token input, Qwen3.8 Flash-Next (s) & 84.28 (no folding) & \textbf{5.00} & 16.9$\times$ \\
\midrule
Tool & Tool calls per web lookup & 4 (search-then-fetch) & \textbf{1} & $-$3 rounds \\
 & Characters returned to the model (median) & 18,779 & \textbf{3,087} & $-$84\% \\
 & Lookup wall-clock time (median, s) & 12.4 & \textbf{6.8} & $-$45\% \\
\bottomrule
\end{tabular}
\end{table}

\subsection{Experimental Setup}
\label{sec:exp-setup}

\paragraph{Platforms and models.} The reference machine is an RTX 5090 laptop with a 24\,GB GPU and 192\,GB of host memory. We additionally use an RTX 5070 Ti laptop with a 12\,GB GPU, RTX Spark, a MacBook Pro with an M5 Max and 128\,GiB of unified memory, and an iPhone 18 Pro Max with 12\,GB of memory (Table~\ref{tab:devices}). We evaluate eleven models from 2B to 1.6T parameters, seven of which have at least 125B parameters (Table~\ref{tab:models}). Every checkpoint runs in its published encoding, without retraining or conversion.

\paragraph{Protocol.} Prefill throughput is measured on 8,192 fresh prompt tokens. Decode throughput is measured over 200 decoding steps. We report the median of three runs, each in a fresh process. LUMI runs in its lossless configuration unless stated otherwise (Appendix~\ref{app:lumi-protocol}).

\subsection{Model Scale and Throughput}
\label{sec:exp-scale}

\paragraph{Protocol.} To measure scale, we run each model from its published checkpoint on the NVIDIA devices and compare its size with the largest model that each prior local inference system reports. To measure speed on identical hardware, we pair LUMI on each checkpoint with the fastest runtime that runs the same checkpoint on the same device, chosen among MLX-LM, Strata~\citep{strata}, ds4~\citep{ds4} and oMLX~\citep{omlx} on the MacBook Pro and LES~\citep{les} on the iPhone; both runtimes of a pair run in one session.

\begin{table}[t]
\centering\footnotesize
\setlength{\tabcolsep}{5pt}
\caption{Throughput of LUMI on discrete NVIDIA GPUs and RTX Spark, in tokens/s. Prefill uses 8,192 fresh tokens. ``Lossy'' enables the acceleration of Appendix~\ref{app:lossy}. $^\dagger$Single run. $^\ddagger$Selected dense projections use a smaller runtime format, with routed experts in their native encoding. $^\S$Lossless decode measured in an earlier run of the generic tiered runtime at a 16K context; all other values use the dedicated runtime and the protocol of Appendix~\ref{app:lumi-protocol}.}
\label{tab:throughput}
\begin{tabular}{@{}lllrrrr@{}}
\toprule
 & & & \multicolumn{2}{c}{Prefill} & \multicolumn{2}{c}{Decode} \\
\cmidrule(lr){4-5}\cmidrule(l){6-7}
Model & Encoding & Device & lossless & lossy & lossless & lossy \\
\midrule
DeepSeek-V4-Pro (1.6T) & FP4/FP8$^\ddagger$ & RTX 5090 & 14.55 & 28.57 & 2.07$^\S$ & 2.41 \\
Muse Spark Open (816B) & NVFP4$^\ddagger$ & RTX 5090 & 37.94 & 63.80 & 2.60 & 2.59 \\
GLM-5.3 (744B) & NVFP4$^\ddagger$ & RTX 5090 & 62.78 & 90.61 & 2.38 & 2.71 \\
DeepSeek-V4.1-Flash (748B) & FP8 & RTX 5090 & 22.35$^\dagger$ & 326.11 & 9.87 & 11.16 \\
 & NVFP4 & RTX 5090 & 27.72 & 157.18 & 9.35 & 10.60 \\
 & 2.00\,bpw & RTX 5090 & 42.21$^\dagger$ & 905.15$^\dagger$ & 20.52 & 22.59 \\
 & NVFP4 & RTX 5070 Ti & 22.27 & 77.28 & 4.53 & 5.36 \\
 & 2.00\,bpw & RTX 5070 Ti & 31.73 & 544.77 & 9.38 & 10.62 \\
DeepSeek-V4-Flash (284B) & FP4/FP8 & RTX 5090 & 165.57 & 525.28 & 13.17 & 14.94 \\
 & FP4/FP8 & RTX 5070 Ti & 60.08 & 216.10 & 5.78 & 6.74 \\
Qwen3.8 Flash-Next (125B) & IQ3\_S & RTX Spark & 187.69$^\dagger$ & 194.11$^\dagger$ & 3.95 & 4.37 \\
\bottomrule
\end{tabular}
\end{table}

\paragraph{LUMI serves models far beyond device memory.} On the 24\,GB laptop, LUMI runs every model up to 1.6T parameters (Table~\ref{tab:throughput}). The four checkpoints above 700B parameters decode at 2.1 to 9.9 tokens/s, including DeepSeek-V4-Pro at 2.07 tokens/s, whose expert pool is 4.8$\times$ larger than the host cache. With a 12\,GB GPU, the 748B DeepSeek-V4.1-Flash still decodes at 9.38 tokens/s in its 2.00\,bpw build, about twice the rate that Strata reports for the same checkpoint on a comparable 12\,GB desktop GPU (Appendix~\ref{app:reported}). On the iPhone, it decodes at about 1.5 tokens/s with a peak memory footprint of 1.2\,GB. These models are 2.1$\times$ and 16$\times$ larger than the largest models that prior systems report on a laptop or workstation and on a phone, respectively (Figure~\ref{fig:position}). If exactness is not required, lossy acceleration raises decode throughput by a further 10 to 18\% on all models except Muse Spark Open, and prefill throughput by up to 21$\times$ (Appendix~\ref{app:consistency}).

\begin{table}[t]
\centering\footnotesize
\setlength{\tabcolsep}{4pt}
\caption{Paired comparison with the strongest runtime available for each checkpoint, in tokens/s: both runtimes run the same checkpoint in one session on the same device. The last column is the decode speedup of LUMI. Model sizes are given in Table~\ref{tab:throughput}.}
\label{tab:paired}
\begin{tabular}{@{}llrrlrrr@{}}
\toprule
 & & \multicolumn{2}{c}{LUMI} & \multicolumn{3}{c}{Other runtime} & \\
\cmidrule(lr){3-4}\cmidrule(lr){5-7}
Model & Encoding & Prefill & Decode & Runtime & Prefill & Decode & Speedup \\
\midrule
\multicolumn{8}{@{}l}{\emph{MacBook Pro (M5 Max, 128\,GiB unified memory)}} \\
DeepSeek-V4.1-Flash & native FP8/MXFP4 & 90.55 & 8.30 & oMLX & 9.35 & 0.55 & \textbf{15.1$\times$} \\
 & GSQ-RCO 2.00\,bpw & 655.10 & 16.84 & Strata & 570.06 & 16.87 & 1.00$\times$ \\
GLM-5.3 & Q2\_K / Q8\_0 & 56.17 & 4.12 & ds4 & 67.17 & 3.35 & \textbf{1.23$\times$} \\
GLM-5.3 Flash & mixed Q2 GGUF & 369.89 & 38.22 & ds4 & 445.71 & 35.57 & \textbf{1.07$\times$} \\
DeepSeek-V4-Flash & mixed AWQ 2/3/8-bit & 977.95 & 40.09 & oMLX & 839.66 & 39.91 & 1.00$\times$ \\
Qwen3.8 Flash-Next & Q2\_0 / Q8\_0 & 2,035.11 & 90.71 & Strata & 1,831.57 & 86.08 & \textbf{1.05$\times$} \\
 & DownLS Q2\_0 & 1,974.70 & 87.59 & Strata & 2,104.98 & 87.75 & 1.00$\times$ \\
Qwen3.6-35B-A3B & native BF16 & 2,643.73 & 75.11 & oMLX & 2,549.27 & 71.49 & \textbf{1.05$\times$} \\
 & MLX 4-bit & 6,480.72 & 146.14 & oMLX & 6,083.63 & 135.20 & \textbf{1.08$\times$} \\
\midrule
\multicolumn{8}{@{}l}{\emph{iPhone 18 Pro Max (12\,GB memory)}} \\
MiniCPM-V 4.7 & Q3\_K experts & 189.30 & 11.66 & LES & 138.99 & 9.28 & \textbf{1.26$\times$} \\
\bottomrule
\end{tabular}
\end{table}

\begin{figure}[t]
  \centering
  \includegraphics[width=\linewidth]{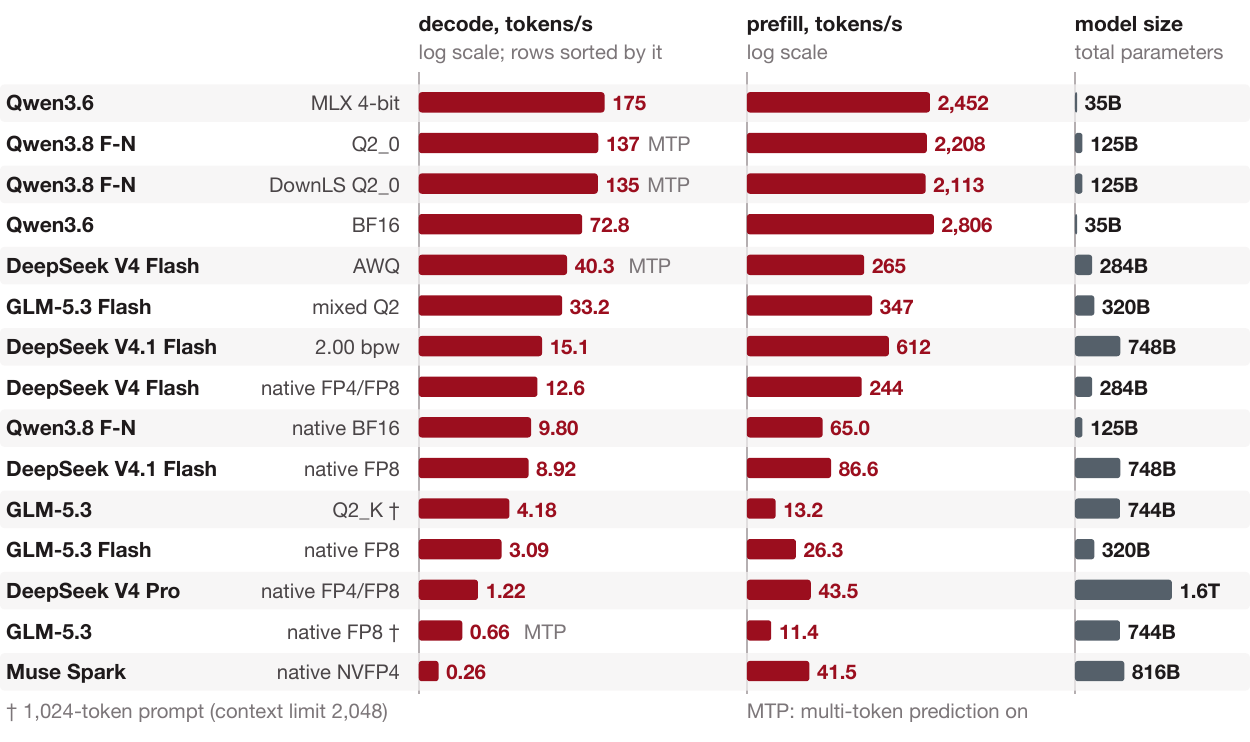}
  \caption{\textbf{LUMI on a MacBook Pro} (M5 Max, 128\,GiB unified memory). Each row corresponds to one checkpoint serving a single request of 8,192 prompt tokens and 200 generated tokens. The panels give decode throughput, by which the rows are ordered, prefill throughput, both on a logarithmic scale, and the total parameter count. The two GLM-5.3 rows use a 1,024-token prompt. Table~\ref{tab:mac} reports the corresponding values, including peak memory.}
  \label{fig:mac}
\end{figure}

\paragraph{On identical hardware, LUMI matches or outperforms every runtime, most when the model exceeds memory.} On the eight MacBook Pro checkpoints that fit in unified memory, the decode throughput of LUMI is within 0.5\% of the baseline on three and 5 to 23\% higher on five (Table~\ref{tab:paired}). The native FP8 DeepSeek-V4.1-Flash exceeds the 128\,GiB of unified memory, and there LUMI decodes 15$\times$ and prefills 9.7$\times$ faster than oMLX. On the iPhone, LUMI decodes 26\% and prefills 36\% faster than LES. Since the two runtimes of a pair differ in their whole implementation, and LUMI integrates the expert scheduling of LES on the iPhone, these comparisons measure runtimes as a whole. Figure~\ref{fig:mac} shows the throughput and peak memory of every MacBook Pro checkpoint.

\paragraph{Where LUMI does not lead.} ds4 and Strata prefill 7 to 20\% faster than LUMI on three Q2 checkpoints. Lossy acceleration does not raise the decode throughput of Muse Spark Open (2.60 and 2.59 tokens/s). The gains of LUMI are thus concentrated where its design targets: they grow with the ratio between model size and device memory.

\subsection{Analysis of LUMI}
\label{sec:exp-fidelity}

\paragraph{Exactness.} The lossless optimizations of LUMI change only where weights reside and when they move. Across all 61 layers of DeepSeek-V4-Pro, the captured per-layer graphs produce bit-identical results to launching each kernel individually. Two builds that differ in GPU slot count and anchor placement produce identical 129,280-entry logit vectors after 200 decoded tokens. All fifteen MacBook Pro checkpoints pass a regression test against reference tokens or logits (Table~\ref{tab:mac}); the 2-bit DeepSeek-V4.1-Flash, for instance, reproduces full-vocabulary logits at 129 of 129 positions.

\begin{table}[t]
\centering\footnotesize
\caption{Decode latency of one DeepSeek-V4-Pro token on the reference laptop (120\,GiB host cache, 88 GPU slots), in ms, as the optimizations of LUMI are enabled one at a time. \emph{Storage wait}: time spent waiting for expert reads from SSD. \emph{Exposed copy wait}: time spent waiting for host-to-device copies that are not hidden behind storage reads. \emph{Non-movement}: attention, expert computation and kernel-launch overhead. The first two rows perform identical storage reads with identical hit and miss counts; route classification is not shown.}
\label{tab:breakdown}
\begin{tabular}{@{}lrrrr@{}}
\toprule
Configuration & Token time & Storage wait & Exposed copy wait & Non-movement \\
\midrule
Serial movement & 1,020 & 471 & 291 & 200 \\
+ overlapped transfers (Eq.~\ref{eq:overlap}) & 902 & 471 & \textbf{87} & 200 \\
+ per-layer graphs, PCIe Gen5 drive & \textbf{553} & 297 & -- & \textbf{64} \\
\bottomrule
\end{tabular}
\end{table}

\paragraph{Where the time goes.} We record the time spent in each stage of decoding DeepSeek-V4-Pro on the reference laptop while enabling the mechanisms of LUMI one at a time (Table~\ref{tab:breakdown}). Overlapping host-to-device copies with storage reads reduces the exposed copy wait from 291 to 87\,ms while every hit and miss count remains unchanged, as Equation~\ref{eq:overlap} predicts. Per-layer graphs reduce the non-movement time from 200 to 64\,ms, of which 63\,ms is GPU computation. With a PCIe Gen5 drive, a token takes 553\,ms (1.81 tokens/s), of which 297\,ms is spent reading about 98.5 experts at 11.6\,GB/s. Host overhead is thus effectively eliminated, and the remaining latency is set by storage bandwidth: enlarging the host cache from 120 to 160\,GiB reduces storage reads by 16.6\% and token latency from 548.9 to 507.3\,ms (Appendix~\ref{app:breakdown}).

\begin{table}[t]
\centering\footnotesize
\caption{Design choices of prior offloading systems (Table~\ref{tab:lumi-design}), implemented in LUMI and measured on the reference laptop with DeepSeek-V4-Pro. ``Double misses'' are experts that miss in both the GPU and the host cache, the only ones whose prefetching could save time. Details in Appendix~\ref{app:lessons}.}
\label{tab:offload}
\begin{tabular}{@{}>{\raggedright\arraybackslash}p{0.22\linewidth}>{\raggedright\arraybackslash}p{0.52\linewidth}>{\raggedright\arraybackslash}p{0.2\linewidth}@{}}
\toprule
Technique & Measurement & Effect \\
\midrule
Speculative prefetching & heat-table and previous-token predictors cover at most 1\% of double misses; a cross-layer prefetcher reaches a 2\% hit rate (break-even $\approx$50\%) & decode 20\% slower \\
Segmented LRU & host hit rate $+$1.9 points, GPU hit rate lower & token time $-$0.6\% (noise) \\
LFU & --- & token time $+$78\% \\
4$\times$ GPU slots & hit rate rises from 11\% (88 slots) to 26\% (352 slots) when recorded routing decisions are replayed in simulation & $\approx$704 slots (24\,GB) needed \\
CPU expert execution & CPU expert kernel slows from 10.7 to 3.7--7.5\,GB/s during concurrent copies & almost no gain \\
Whole-layer prefill & 1,469 vs.\ 507\,GiB read for a 462-token prompt & TTFT 225 vs.\ 104\,s \\
\bottomrule
\end{tabular}
\end{table}

\paragraph{Techniques of prior offloading systems do not help beyond memory.} We implemented each design choice of prior systems (Table~\ref{tab:lumi-design}) in LUMI and measured it with DeepSeek-V4-Pro on the reference laptop (Table~\ref{tab:offload}). Speculative prefetching slows decoding by 20\%, because the experts that miss in both caches are rarely used ones whose selection cannot be predicted from past routing decisions. Alternative replacement policies do not help, because expert usage is spread almost uniformly, so that no small subset of experts accounts for most accesses; the hit rate is therefore limited by cache capacity rather than by the replacement policy. Executing experts on the CPU yields almost no gain, because CPU expert kernels share the memory controller with the copies they are meant to avoid. Whole-layer prefill reads 2.9$\times$ as many bytes as the wave prefill of LUMI. In terms of Equation~\ref{eq:cost}, LUMI thus removes the redundant movement from both inference terms: in decoding, it eliminates the exposed copy wait without changing any storage read; in prefill, it removes two thirds of the bytes read.

\subsection{Log-Structured Context}
\label{sec:exp-context}

\paragraph{Protocol.} We measure the two effects of LSC on latency. For cross-turn reuse, Qwen3.6 runs on the MacBook Pro with and without carrying the KV cache across turns, and we compare the time-to-first-token (TTFT) of follow-up turns. For extractive folding, three models run on the RTX 5090 laptop with greedy decoding on a retrieval test: a single message of about 288K tokens, far larger than the window, contains one unique record that the model must return, and a follow-up question about the record is then asked. Requests with folding enabled and disabled alternate in the same worker (Appendix~\ref{app:context-eval}).

\paragraph{KV reuse reduces follow-up latency by more than an order of magnitude.} With the KV cache carried across turns, the TTFT of a follow-up turn decreases from about 3\,s to 0.05--0.08\,s, and the generated outputs are identical. For DeepSeek-V4.1-Flash, keeping the model loaded between replies additionally removes a reload of about 40\,s per reply.

\begin{table}[t]
\centering\footnotesize
\caption{Extractive folding on a retrieval test (RTX 5090 laptop, greedy decoding). A single user message of about 288K tokens, far larger than the window, contains one unique record that the model must return; a follow-up question is then asked about it. \emph{Input $\to$ prefilled tokens}: message length before and after folding. \emph{Cached / input}: tokens of the follow-up served from the KV cache, out of its total input. All three models return the correct record in both turns.}
\label{tab:compaction}
\begin{tabular}{@{}lrrrr@{}}
\toprule
Model & Input $\to$ prefilled tokens & TTFT (s) & Follow-up TTFT (s) & Cached / input \\
\midrule
Qwen3.6 NVFP4 & 288,087 $\to$ 1,661 & 1.40 & 1.41 & -- / 1,705 \\
Qwen3.8 Flash-Next 3.50\,bpw & 288,035 $\to$ 1,661 & 5.64 & 2.13 & 1,687 / 1,709 \\
DeepSeek-V4.1-Flash 2.00\,bpw & 288,241 $\to$ 1,648 & 11.30 & 3.35 & 1,666 / 1,678 \\
\bottomrule
\end{tabular}
\end{table}

\paragraph{Folding handles inputs far beyond the window without losing the answer.} Folding reduces the 288K-token message to about 1.66K prefilled tokens, and all three models return the correct record in both turns (Table~\ref{tab:compaction}); for the two models that report cache statistics, 98 to 99\% of the follow-up input is served from the KV cache. On a 214,724-token input, folding reduces the TTFT of Qwen3.8 Flash-Next from 84.28 to 5.00\,s, a 16.9$\times$ reduction, and the answer is correct in both configurations. In a 90-turn conversation in which facts are corrected midway, all three models report the corrected values. For inputs below the folding threshold, enabling folding changes throughput by at most about 3\%.

\paragraph{Where it fails.} Because excerpts are selected for the latest question, a follow-up after folding may select different spans and no longer match the previous KV state: in a 2,048-token window, follow-up TTFT rises from 1.73 to 5.41\,s for Qwen3.8 Flash-Next and from 1.02 to 4.10\,s for DeepSeek-V4.1-Flash. Extraction may also drop entities that the question does not mention, and our folding tests are synthetic.

\subsection{FusedSearch}
\label{sec:exp-search}

\paragraph{Protocol.} We use 20 representative Chinese and English queries, from technical documentation to exchange rates and local news (Appendix~\ref{app:search-queries}). The baseline reproduces the search-then-fetch loop of a standard agent: one search call, followed by fetching the top three results one after another, as a model would in three further rounds. FusedSearch requests six results and reads three pages within one call. Both use the same search sources and page reader and exclude the paid Baidu API; their order alternates between queries, and caches are cleared before each run. Model time is excluded, so the differences are a lower bound on the savings with a local model.

\begin{table}[t]
\centering\small
\caption{Cost of one web lookup, measured over 20 queries (medians, with ranges in parentheses). The number of tool calls is a lower bound on the number of model rounds. Model time is excluded, so the differences in wall-clock time are a lower bound on the savings when a local model is in the loop.}
\label{tab:search-results}
\begin{tabular}{lrr}
\toprule
 & Search-then-fetch & FusedSearch \\
\midrule
Tool calls (model rounds, at least) & 4 & \textbf{1} \\
Characters returned to the model & 18,779 (2,066--39,058) & \textbf{3,087} (1,905--4,402) \\
Tool wall-clock time (s) & 12.4 (4.3--16.3) & \textbf{6.8} (3.1--8.3) \\
Pages read (mean, out of 3) & \textbf{2.15} & 1.85 \\
\bottomrule
\end{tabular}
\end{table}

\paragraph{One tool call instead of four, with 6.3$\times$ less text.} Each lookup requires one tool call instead of four, which removes at least three model rounds, each of which would have decoded a tool call and re-processed the accumulated context only to add one more page (Table~\ref{tab:search-results}). The text returned to the model decreases by 6.3$\times$, from a median of 18,779 to 3,087 characters; it is smaller for 19 of the 20 queries and never exceeds 4,402 characters, whereas full pages reach 39,058.

\paragraph{Lower and bounded latency.} FusedSearch is faster on all 20 queries, with a median of 6.8\,s and a maximum of 8.3\,s, within the 9.8\,s bound of Section~\ref{sec:fusedsearch}. The search-then-fetch loop takes a median of 12.4\,s and up to 16.3\,s, of which 9.0\,s is spent reading pages sequentially.

\paragraph{Where it fails.} The deadline bound reduces coverage: pages that exceed the reading budget are omitted, so FusedSearch extracts passages from 1.85 of the three pages on average, compared with 2.15 for sequential fetching. When the passages are insufficient, the model falls back to fetching a full page with \texttt{web\_fetch}, which reintroduces one round.

\section{Conclusion}
\label{sec:conclusion}

We presented ESPA, an efficient and secure personal assistant that runs trillion-parameter MoE models entirely on consumer devices, so that sensitive personal data never has to reach a cloud provider. Its design rests on the insight that, beyond memory, on-device intelligence is bound by redundant data movement rather than computation, and on a unified principle: eliminate this movement while restricting external interactions to user-authorized operations. LUMI eliminates redundant movement in model inference and serves a 1.6T-parameter model on a 24\,GB laptop GPU and a 748B model on a 12\,GB phone, decoding up to 15$\times$ faster than oMLX with bit-exact lossless outputs; Log-Structured Context does so in context processing, making context reuse incremental and reducing follow-up TTFT from 3\,s to below 0.1\,s; and FusedSearch does so in tool execution, answering a lookup in one bounded call with 6.3$\times$ less text. These results show that efficient, frontier-scale personal intelligence is feasible without relinquishing control of sensitive personal data.

\bibliographystyle{plainnat}
\bibliography{references}

\clearpage
\appendix
\cjkbegin
\section{LUMI: Additional Design Details}
\label{app:lumi}

\subsection{Phase-Aware Cache Sizing}
\label{app:cache-sizing}

Prefill and decode place different demands on memory. Prefill needs workspace for token tiles and expert waves, while decode can hand much of that workspace back to resident experts. When lossy acceleration is enabled on DeepSeek-V4.1-Flash, the runtime checks free memory before expanding the GPU cache for decode and releases the extra slots before the next prefill; in a Windows decode run on the RTX 5090 laptop, this grew the FP8 GPU cache from 588 to 729 expert slots. On the iPhone, the operating system's memory allowance for the app directly caps both the prefill batch size and the expert lookahead.

\subsection{Weight Format}
\label{app:ftw}

LUMI converts each checkpoint once into FTW, the on-disk format inherited from FreeToken~\citep{freetoken}. Conversion preserves the native data type and packed bytes of every tensor: 4-bit, FP8 and mixed GGUF quantizations are copied verbatim without re-quantization. All tensors belonging to a routed expert are laid out as one contiguous row, with every tensor start and shard boundary aligned to 4\,KiB for direct I/O, and every tensor is verified against a checksum before the converted index is published. In DeepSeek-V4-Pro, a single expert row contains four banks totaling 33.47\,MiB (Table~\ref{tab:ftw}), so one 384-expert layer spans 12.55\,GiB. The expert row is the atomic unit of movement in LUMI: every SSD read, host-to-device copy and eviction operates on a full expert.

\begin{table}[h]
\centering\small
\caption{One routed expert of DeepSeek-V4-Pro in FTW format. Native 4-bit weights and their E8M0 scales are preserved unchanged.}
\label{tab:ftw}
\begin{tabular}{llll}
\toprule
Bank & Shape & Type & Size \\
\midrule
gate/up weights & $6144 \times 3584$ & packed FP4 & 21.00\,MiB \\
down weights & $7168 \times 1536$ & packed FP4 & 10.50\,MiB \\
gate/up scales & $6144 \times 224$ & E8M0 & 1.31\,MiB \\
down scales & $7168 \times 96$ & E8M0 & 0.66\,MiB \\
\midrule
Expert row & & & 33.47\,MiB \\
\bottomrule
\end{tabular}
\end{table}

\subsection{Enforcing Inclusion}
\label{app:lumi-inclusion}

LUMI enforces inclusion wherever races could break it. Load-time planning caps the GPU pool at the size of the host pool, a host slot cannot be reclaimed while the GPU holds or is filling the same expert, and any host slot that feeds an in-flight copy is reference-counted until the DMA completion event fires, so that a subsequent SSD read cannot overwrite active source bytes. Inclusion also eliminates a deadlock that is possible in non-inclusive designs, in which more distinct experts end up pinned on the GPU than the host pool can back.

\subsection{Prefill}
\label{app:lumi-prefill}

A long prompt activates most experts in every layer, which makes it tempting to read each layer wholesale into a GPU staging buffer and run one grouped GEMM. We implemented this whole-layer path and compared it with a wave-based path that processes token chunks in waves sized to the GPU pool and reads only the experts routed by each chunk. On a 462-token prompt with DeepSeek-V4-Pro, the whole-layer path read 1,469\,GiB from SSD and took 225\,s to the first token, whereas the wave path read 507\,GiB and took 104\,s. Both achieved the same effective read bandwidth, so prefill time tracked the bytes read, and LUMI uses waves by default.

Inside the wave loop, LUMI hides I/O latency in three ways: it prefetches the experts of the next wave into reserved host slots while the current wave computes, starts reading experts chosen by the leading queries of a tile before the rest of the tile finishes routing, and hands finished copies to the compute stream through CUDA events rather than full device synchronization. Each loaded expert is reused across every query in the chunk that routes to it, and shared projections are batched across the chunk. A layer-major sweep extends reuse across consecutive fixed-size tiles by staging activations in bounded host buffers and sweeping several tiles layer by layer, trading activation traffic for fewer expert transfers. We accepted each optimization only after verifying exact agreement of the prefill logits with the baseline at identical checkpoints, precisions and chunk boundaries. Finally, KV prefix caching lets follow-up turns prefill only newly appended tokens, which Log-Structured Context exploits (Section~\ref{sec:lsc}).

\subsection{Low-Bit Kernels and Lossy Acceleration}
\label{app:lossy}

Because FTW keeps the native encoding of each checkpoint, LUMI computes directly on packed low-bit weights: native FP4 and FP8 blocks, NVIDIA NVFP4, and mixed GGUF quantizations down to 2.00 bits per weight. In single-token decode, each projection sees only one input vector, leaving no batch dimension over which to amortize a dequantized matrix. Our decode kernels therefore unpack and scale weight tiles inside the matrix--vector product without writing a BF16 intermediate back to memory, and fuse normalization and adjacent small operations. DeepSeek-V4.1-Flash in FP8 uses fused block-FP8 dense projections where reduction and rounding rules match; the GSQ-RCO 2.00\,bpw build computes expert projections directly from mixed packed GGUF weights; and Muse Spark Open uses fused FP6 gate and output projections. When a native format would require a large host-side buffer, LUMI requantizes that single tensor on the device, keeping the output head of DeepSeek-V4-Pro resident in block FP8 rather than copying it in BF16 on every step.

LUMI also provides opt-in lossy acceleration, selected when a model is loaded. During decode, it drops the lowest-weight routed expert in each layer and rescales the remaining router weights in FP32 to preserve their sum, evaluating five routed experts per layer instead of six on DeepSeek models. Prefill can additionally combine reduced routing with half-precision tensor-core batches. Because lossy acceleration alters the function computed by the model, every measurement we report states whether it was enabled.

\subsection{Unified-Memory Backends}
\label{app:backends}

On unified-memory devices, host and GPU memory merge and the hierarchy reduces to two tiers: SSD and unified memory. On Apple silicon, the Metal backends of LUMI stream routed experts from SSD into a fixed pool of per-layer slots, compute on resident experts while background workers fetch misses, and retain recently used experts across requests. On the iPhone, the same design runs inside the app process: the checkpoint resides in app storage, while only the non-expert weights and a compact expert cache occupy RAM. The iPhone backend integrates Lookahead Expert Scheduling (LES)~\citep{les} to stream the original expert files, pairing Metal kernels with a bounded cache and lookahead to reduce read stalls. On RTX Spark, LUMI keeps a single persistent weight copy inside one bounded CUDA allocation, reads through unbuffered Windows I/O via a small pinned staging buffer without a separate host weight bank, overlaps SSD fills with computation on resident experts, and merges expert outputs in a deterministic order. LUMI also includes an experimental operator-level runtime that brings up other decoder MoE architectures from reference code on top of the same caches and execution plans; it guarantees correctness but not the speed of a hand-tuned path.

\section{The Agent Layer: Additional Details}
\label{app:agent}

\subsection{Deployments}
\label{app:deployments}

The same two-layer split applies to every platform we support. On Linux and Windows machines with discrete NVIDIA GPUs, LUMI runs as a local service alongside a native host agent and a browser workspace, while a companion manager handles checkpoint conversion, model loading and memory budgets. On Apple-silicon Macs, ESPA runs as a native app backed by the Metal runtime of LUMI over unified memory. On the iPhone, the app either executes a model on the device or pairs with the user's Mac to reuse the model loaded there. On RTX Spark, an ARM64 Windows system with 32\,GiB of unified memory, LUMI streams weights from SSD into a single bounded unified-memory cache.

\subsection{Retrieval Safeguards}
\label{app:retrieval}

Several safeguards keep memory retrieval local and partitioned. Note search reads only from the current snapshot; clearing a thread removes its history from recall while keeping durable preferences; and switching embedding models starts a fresh index rather than mixing incompatible vectors. If local embeddings are unavailable, ESPA falls back to bounded lexical search over notes and never routes text to a cloud embedding API. Optional at-rest encryption protects stored text, although not vector indices or partition metadata. ESPA also maintains scheduled routines and reminders that trigger local tasks or scheduled mail while the host is running.

\subsection{Applications}
\label{app:apps}

Table~\ref{tab:apps} summarizes the applications that ESPA connects to. To send a WeChat message on Windows, for instance, ESPA focuses the signed-in window, verifies that the active chat matches the target recipient, enters text, images and files in sequence, and checks each sent item; when the client exposes no accessibility tree, on-device OCR reads the chat title, the draft box and the sent bubble. If any receipt fails verification, ESPA halts the remaining items and asks the user to inspect the chat before retrying.

\begin{table}[h]
\centering\small
\caption{Applications supported by ESPA. The browser workspace (Linux, Windows) and the native app (macOS, iPhone) share the same conversation and tool protocol.}
\label{tab:apps}
\begin{tabular}{p{0.15\linewidth}p{0.58\linewidth}p{0.18\linewidth}}
\toprule
Application & What ESPA can do & Platforms \\
\midrule
Mail & read messages, send plain-text mail, schedule a message, check the outbox (Outlook through Microsoft Graph; Apple Mail) & Windows, macOS \\
Calendar & add, look up, reschedule and delete events in an offline local calendar, in Outlook or Google Calendar, or in Apple Calendar & Windows, macOS \\
Reminders & create reminders, recurring routines and scheduled tasks & Linux, Windows, macOS \\
Meetings & book, look up, reschedule and cancel Tencent Meeting sessions and return the verified join link & Windows \\
Messaging & send WeChat text, pictures and files to a named contact & Windows \\
Terminal & run commands and scripts after confirmation & macOS, Windows \\
Web & keyword search, opening public pages in an isolated browser, daily paper lists, news feeds and market quotes & Linux, Windows \\
Files and notes & read and write files in a scoped workspace; keep notes & all \\
Devices & send commands to a user-provided robot or device API & macOS \\
\bottomrule
\end{tabular}
\end{table}

\subsection{Security Controls}
\label{app:controls}

\paragraph{Scope of the local configuration.} Although ESPA can be connected to a cloud provider if a user chooses, this paper studies the local configuration, in which no remote model endpoint is contacted. On the iPhone, the chat path runs directly from the user interface to the in-app runtime and local weight shards, with no remote inference endpoint and no chat telemetry.

\paragraph{Binding approval to the payload.} On supported replay paths, ESPA executes the exact arguments that the user approved rather than asking the model to regenerate them, which binds consent to a concrete payload while keeping credentials out of the approval view.

\paragraph{Sensitive-data recognizers.} Detection pairs format-specific recognizers, such as Chinese ID numbers, mobile numbers, private-key headers and common API-key prefixes, with labeled-field patterns in Chinese and English.

\paragraph{What the transfer log covers.} The transfer log records the tool calls of ESPA rather than acting as a system-wide packet sniffer, and an approval prompt alone does not guarantee remote delivery, which is why ESPA requires a tool receipt before reporting success.

\paragraph{Pairing and isolation.} A phone pairs with a host workspace only through an explicit handshake. The host displays an invitation that contains its address and certificate fingerprint, and the user enters a separate six-digit code that expires after two minutes. The paired client receives a secure, HTTP-only session cookie, and the host can inspect or revoke paired devices at any time; modifying the assistant configuration from a paired phone requires an additional grant. Finally, the built-in browser of ESPA is isolated from the user's personal browser and accepts only public HTTPS URLs whose DNS records resolve to publicly routable addresses, which prevents a malicious page or model output from reaching local-network services.

\section{LUMI Evaluation: Additional Details and Results}
\label{app:eval}

\subsection{Devices, Models and Protocol}
\label{app:lumi-protocol}

\paragraph{Devices.} Table~\ref{tab:devices} lists our test hardware. The two NVIDIA laptops run Linux for throughput measurements and are also validated on Windows~11; the RTX 5090 laptop serves as the reference machine throughout Section~\ref{sec:exp}.

\begin{table}[h]
\centering\small
\caption{Devices used in the evaluation.}
\label{tab:devices}
\begin{tabularx}{\linewidth}{@{}l>{\raggedright\arraybackslash}X l l@{}}
\toprule
Device & Processor and GPU & Memory & OS \\
\midrule
RTX 5090 laptop & Core Ultra 9 290HX Plus, RTX 5090 Laptop & 24\,GB GPU, 192\,GB host & Linux, Windows 11 \\
RTX 5070 Ti laptop & Core Ultra 9 386H, RTX 5070 Ti Laptop & 12\,GB GPU, 64\,GB host & Linux, Windows 11 \\
RTX Spark & N1X & 32\,GiB unified & Windows 11 ARM64 \\
MacBook Pro & Apple M5 Max, 40-core GPU & 128\,GiB unified & macOS 26 \\
iPhone 18 Pro Max & Apple A20 Pro & 12\,GB unified & iOS \\
\bottomrule
\end{tabularx}
\end{table}

\paragraph{Models.} Table~\ref{tab:models} lists the eleven models evaluated. Seven span 125B to 1.6T parameters, while the smaller checkpoints serve as fast options on laptops and as interactive models on the phone. Every checkpoint runs in its published encoding, whether official or from a community quantization project, and LUMI adds no quantization to routed experts. Where a 24\,GB GPU requires storing selected dense projections in a smaller runtime format, we note it explicitly.

\begin{table}[h]
\centering\small
\caption{Models evaluated. Parameter counts are total / activated per token for MoE models. $^*$552B backbone plus a 196B Engram table.}
\label{tab:models}
\begin{tabular}{lll}
\toprule
Model & Parameters & Checkpoint encodings used \\
\midrule
DeepSeek-V4-Pro~\citep{deepseekv4pro} & 1.6T / 49B & native FP4 experts, FP8 dense \\
Muse Spark Open & 816B / 42B & NVFP4 \\
GLM-5.3 & 744B / 40B & NVFP4; FP8; Q2\_K/Q8\_0 GGUF \\
DeepSeek-V4.1-Flash~\citep{deepseekv41flash} & 748B$^*$ & native FP4 experts with FP8; NVFP4; GSQ-RCO 2.00\,bpw GGUF \\
DeepSeek-V4-Flash & 284B / 13B & native FP4 experts with FP8; mixed AWQ \\
Qwen3.8 Flash-Next & 125B / 6B & IQ3\_S (3.50\,bpw) and Q2\_0 GGUF; BF16 \\
GLM-5.3 Flash & 320B / 18B & NVFP4; FP8; mixed Q2 GGUF \\
Qwen3.6-35B-A3B & 35B / 3B & BF16; NVFP4; MLX 4-bit; Q2 GGUF \\
MiniCPM-V 4.7 & 35B / 3B & Q3\_K experts, mixed GGUF \\
LFM2.5-8B-A1B & 8B / 1B & MLX 4-bit \\
Qwen3.5-2B & 2B & MLX 4-bit \\
\bottomrule
\end{tabular}
\end{table}

\paragraph{Protocol.} Unless noted otherwise, prefill throughput is measured on 8,192 fresh input tokens. Decode throughput is measured over 200 synchronized steps fed with fixed, pre-recorded input tokens after a 50-token prompt (60 on the iPhone), so that every configuration processes the same token sequence; timings exclude model loading and prefill, and on RTX Spark also the first decode step. We report the median of three fresh-process runs except where a table marks a single run; iPhone figures average two runs. On the RTX 5070 Ti laptop, prefill and decode were timed in separate runs, and lossy decode runs use prefill with full routing. Host expert caches are set to 160\,GiB on the RTX 5090 laptop and 40\,GiB on the RTX 5070 Ti laptop. ``Lossless'' denotes native checkpoint encodings with full routing; ``lossy'' enables the acceleration of Appendix~\ref{app:lossy}. Figure~\ref{fig:devices} plots lossless decode throughput against model size across all five devices.

\begin{figure}[h]
  \centering
  \includegraphics[width=\linewidth]{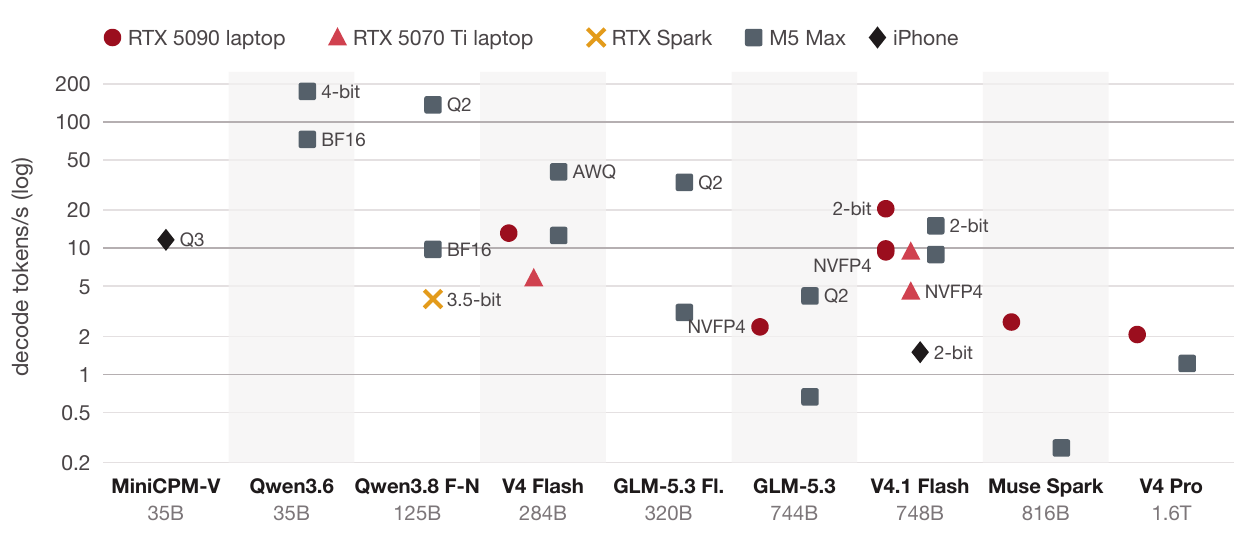}
  \caption{\textbf{Decode throughput against model size.} Each point represents one lossless model, encoding and device from Tables~\ref{tab:throughput}, \ref{tab:mac} and~\ref{tab:iphone}. Because workloads differ across devices, the plot illustrates the operating range of each device rather than a cross-device ranking.}
  \label{fig:devices}
\end{figure}

\subsection{Largest Model Run by Local Systems}
\label{app:throughput}

Throughput on the two NVIDIA laptops and on RTX Spark, with and without lossy acceleration, is given in Table~\ref{tab:throughput} (Section~\ref{sec:exp-scale}). Figure~\ref{fig:position} (Section~\ref{sec:intro}) compares the largest model that ESPA runs with the largest model reported by prior local inference systems.

\subsection{Apple Devices}
\label{app:apple}

Table~\ref{tab:mac} gives the MacBook Pro measurements and Table~\ref{tab:iphone} the iPhone measurements; the paired comparison with other runtimes is in Table~\ref{tab:paired} (Section~\ref{sec:exp-scale}).

\paragraph{MacBook Pro protocol.} Each checkpoint in Table~\ref{tab:mac} serves one request of 8,192 prompt tokens and 200 generated tokens on AC power; prefill throughput is the prompt length divided by the time to first token, and load time is excluded. The two GLM-5.3 checkpoints use a 1,024-token prompt, because the current runner omits the sparse-attention indexer of the model and is exact only within a 2,048-token window. The native DeepSeek-V4.1-Flash and its 2-bit build were run twice in one process, and we report the first repetition (the second gave 86.95 / 8.88 and 645.63 / 18.31 tokens/s); the two Qwen3.8 Flash-Next Q2 builds report the mean over five prompts. Rows marked MTP decode with the multi-token prediction head of the checkpoint, which emits about 2.2 tokens per step on Qwen3.8 Flash-Next; for DeepSeek-V4-Flash AWQ and the DownLS Qwen3.8 build we also list the run without it. Peak memory is the MLX peak unless marked. With MTP disabled, the DeepSeek-V4-Flash AWQ path uses a fused prefill kernel, which is why its prefill is higher in that row. In an earlier 32-token run, DeepSeek-V4-Pro decoded at 1.66 tokens/s on the MacBook Pro with 24 base and 8 extra cache slots per layer; reducing the cache to 10 slots per layer kept the process within a 64\,GiB budget at 1.33 tokens/s with a peak footprint of 63.16\,GiB. The Qwen3.6 NVFP4 checkpoint has no Metal runner yet and is not listed.

\begin{table}[h]
\centering\scriptsize
\caption{LUMI on the MacBook Pro (M5 Max, 128\,GiB unified memory): one request of 8,192 prompt tokens and 200 generated tokens per checkpoint. Throughput in tokens/s, time to first token (TTFT) in seconds, peak memory in GiB. ``Output check'' is the regression check that the run passed. $^a$Configured MLX memory limit. $^b$GPU-resident weights (76.53\,GB); a further 61.8\,GB is file-mapped. $^c$1,024-token prompt. $^d$Sum of expert cache, dense weights and KV cache. $^e$Process resident set.}
\label{tab:mac}
\setlength{\tabcolsep}{3.5pt}
\begin{tabularx}{\linewidth}{@{}l>{\raggedright\arraybackslash}Xrrrr>{\raggedright\arraybackslash}X@{}}
\toprule
Model & Encoding & Prefill & Decode & TTFT & Peak & Output check \\
\midrule
DeepSeek-V4-Pro (1.6T) & native MXFP4/MXFP8 & 43.47 & 1.22 & 188.5 & 96.0$^a$ & 32/32 reference tokens \\
Muse Spark Open (816B) & native NVFP4/BF16 & 41.50 & 0.261 & 197.4 & 81.3 & 44/44 reference tokens \\
DeepSeek-V4.1-Flash (748B) & native FP8/MXFP4 & 86.57 & 8.92 & 94.6 & 106.2 & logits identical across two runs \\
 & GSQ-RCO 2.00\,bpw & 612.01 & 15.07 & 13.4 & 71.3$^b$ & 129/129 positions, logits bit-identical \\
GLM-5.3 (744B)$^c$ & native FP8/BF16, MTP & 11.43 & 0.662 & 89.6 & 79.5$^d$ & 14/14 reference tokens \\
 & Q2\_K experts, Q8\_0 dense & 13.22 & 4.18 & 77.4 & 89.8$^d$ & 14/14 tokens match FP8 \\
GLM-5.3 Flash (320B) & native FP8/BF16 & 26.34 & 3.09 & 311.0 & 83.7 & exact match on reference case \\
 & mixed Q2 GGUF & 347.28 & 33.24 & 23.6 & 106.4 & 8K retrieval case exact \\
DeepSeek-V4-Flash (284B) & native FP4/FP8 & 243.98 & 12.60 & 33.6 & 90.3 & 35/35 frozen tokens \\
 & mixed AWQ 2/3/8-bit, MTP & 265.19 & 40.27 & 30.9 & 102.7 & 200/200 frozen tokens \\
 & mixed AWQ, MTP off & 507.84 & 30.52 & 16.1 & 96.3 & 200/200 frozen tokens \\
Qwen3.8 Flash-Next (125B) & native BF16 & 64.95 & 9.80 & 126.1 & 98.9 & 8 prompts, tokens and logit digests \\
 & Q2\_0 experts, Q8\_0, MTP & 2,207.76 & 137.03 & 3.71 & 41.8$^e$ & 5,003/5,003 reference tokens \\
 & DownLS Q2\_0 GGUF, MTP & 2,112.97 & 134.71 & 3.88 & 41.4$^e$ & 1,000/1,000 tokens, MTP on = off \\
 & DownLS Q2\_0, MTP off & 2,007.01 & 90.17 & 4.08 & 41.4$^e$ & as above \\
Qwen3.6 (35B) & native BF16 & 2,806.47 & 72.85 & 2.92 & 66.3 & 276 tokens and logits vs.\ MLX-LM \\
 & MLX 4-bit & 2,451.80 & 174.95 & 3.34 & 19.9 & 1,042 tokens and logits vs.\ MLX-LM \\
\bottomrule
\end{tabularx}
\end{table}

Table~\ref{tab:paired} comes from a separate session in which LUMI and one other runtime ran the same checkpoint on the same MacBook Pro. Its workload differs from that of Table~\ref{tab:mac}, so the LUMI values in the two tables differ; within a row, both values come from the same session. With stock MLX-LM, which we ran under the protocol of Table~\ref{tab:mac}, Qwen3.6 BF16 reaches 1,892.15 / 59.77 tokens/s (prefill / decode) and the MLX 4-bit build 3,566.79 / 113.00.

\begin{table}[h]
\centering\small
\caption{Throughput on the iPhone 18 Pro Max, in tokens/s.}
\label{tab:iphone}
\begin{tabular}{llcrr}
\toprule
Model & Encoding & Workload (in / out) & Prefill & Decode \\
\midrule
DeepSeek-V4.1-Flash (748B) & 2.00\,bpw & short prompts & -- & $\approx$1.5 \\
MiniCPM-V 4.7 (35B) & Q3\_K & 8,192 / 200 & 189.30 & 11.66 \\
\bottomrule
\end{tabular}
\end{table}

\subsection{Reported Results of Other Runtimes on Other Hardware}
\label{app:reported}

Table~\ref{tab:reported} places LUMI alongside published numbers from other local runtimes on the same or comparable models. Only the iPhone rows represent a controlled comparison: on identical hardware, checkpoint and protocol, LUMI prefills 36\% faster and decodes 26\% faster than LES alone. The remaining rows come from different machines and protocols (Strata and ds4 report generated-token decode rates without specifying routing), so they serve as order-of-magnitude references rather than a strict ranking. On 12\,GB GPUs with 64\,GB of host memory, LUMI decodes the 2-bit DeepSeek-V4.1-Flash checkpoint roughly twice as fast as Strata reports, while Strata reports higher prefill throughput than the lossless path of LUMI, which LUMI surpasses once lossy acceleration is enabled.

\begin{table}[h]
\centering\small
\caption{LUMI beside reported results of other local runtimes, in tokens/s. Strata and ds4 values are taken from their documentation~\citep{strata,ds4}; the prompt length of their prefill is given in parentheses. For LUMI, ``lossless / lossy'' as in Table~\ref{tab:throughput}.}
\label{tab:reported}
\begin{tabular}{lp{0.5\linewidth}rr}
\toprule
Runtime & Model and device & Prefill & Decode \\
\midrule
LUMI & DeepSeek-V4.1-Flash, GSQ-RCO 2.00\,bpw; RTX 5070 Ti laptop (12\,GB GPU, 64\,GB host) & 31.73 / 544.77 & 9.38 / 10.62 \\
Strata & same checkpoint; RTX 5070 desktop (12\,GB GPU, 64\,GB host) & 231 (8K) & $\approx$4.7 \\
ds4 & DeepSeek-V4.1-Flash, Q2; DGX Spark GB10 (128\,GB unified) & $\approx$100 (3.2K) & $\approx$9.3 \\
\midrule
LUMI & MiniCPM-V 4.7, Q3\_K experts; iPhone 18 Pro Max & 189.30 & 11.66 \\
LES & same checkpoint and phone & 138.99 & 9.28 \\
\bottomrule
\end{tabular}
\end{table}

\subsection{Token-Time Breakdown: Further Measurements}
\label{app:breakdown}

\paragraph{Side effects of overlap and graph replay.} Route classification rose from 75 to 161\,ms because early copies launch inside classification and contend with host work for memory bandwidth; combined, classification and copies fell from 365 to 248\,ms. Classification also dropped from 214 to 147\,ms once the host stopped dispatching roughly 12,000 kernels per token alongside it, again with identical hit rates and SSD reads. The remaining exposed copy wait stems from host memory-bandwidth contention between concurrent SSD reads and host-to-device copies: in isolation, the fused gather kernel reaches 39\,GB/s (97\% of a contiguous pinned copy), but it slows to roughly 22\,GB/s while an SSD read is active.

\paragraph{Host cache size.} Host cache capacity sets the floor on SSD misses. In an interleaved test, expanding the host cache from 120\,GiB (15.4\% of experts) to 160\,GiB (20.7\%) reduced SSD reads per token by 16.6\%, shortened the SSD wait by 47\,ms, and lowered token latency from 548.9 to 507.3\,ms. The host-to-device copy volume did not change, since every GPU miss must still cross PCIe regardless of whether it hit in host memory or came from disk. Returns diminish as the pool grows, and on a laptop with 192\,GB of memory, 160\,GiB is close to the upper limit that leaves the operating system enough headroom.

\paragraph{Prefill and decode on a 12\,GB GPU.} We also evaluated later prefill and decode optimizations on the RTX 5070 Ti laptop with a 14\,GiB host cache, where weight movement dominates even more heavily. For decode, lossless improvements, chiefly a larger probation segment in the host cache during decode and per-layer graphs for DeepSeek-V4-Flash, raised the three-run median throughput by 6.7\% on DeepSeek-V4.1-Flash at 2.00\,bpw (6.36 to 6.78 tokens/s), by 7.4\% in NVFP4, and by 11.1\% on DeepSeek-V4-Flash with identical computation; enabling lossy acceleration raised these gains to 24.7\%, 32.1\% and 33.3\%. For prefill, a single screening run on a 1,158-token cold prompt showed that reading experts for the first routed queries ahead of time reduced the time to first token of DeepSeek-V4.1-Flash by 13.4\% at 2.00\,bpw and by 16.2\% in NVFP4, while event-based handoff of completed copies to the compute stream reduced it by 25.3\% on DeepSeek-V4-Flash, all with exact logit agreement.

\subsection{Numerical Consistency}
\label{app:consistency}

The lossless optimizations of LUMI change where weights reside and when transfers are issued, never what is computed, and we verify this directly. Transfer overlap left every hit rate and expert count unchanged (Section~\ref{sec:exp-fidelity}). Per-layer CUDA graphs matched eager execution bit for bit across all 61 layers. Every accepted prefill optimization matched the full-vocabulary logits of the baseline exactly at the checked positions. For DeepSeek-V4-Pro, two runtime builds that differ in GPU slot count and anchor placement produced identical 129,280-entry vocabulary vectors after 200 decoded tokens. On the iPhone, lossless MiniCPM-V matched the full-logit fingerprints of its reference implementation across all 200 diagnostic steps. Lossy acceleration does alter outputs: on the same fixed sequence, reducing MiniCPM-V from eight routed experts to six preserves the lossless top-1 prediction on 196 of 200 steps, and reducing it to four preserves it on 186 of 200.

\section{Log-Structured Context: Additional Details}
\label{app:context}

\paragraph{Life of a request.} Given a request in natural language, the assistant extends the previous prompt with the new user turn, recent tool results and a bounded number of recalled memory passages, and attaches the schemas of the enabled tools. LUMI prefills only the tokens that are not already in its KV cache and decodes a response. When the model emits a tool call, ESPA checks it against the user's saved permissions. Local actions execute immediately or after a brief confirmation; actions that cross the network, such as sending an email or issuing a web search, pause and present their destination and payload for approval. The final answer is presented together with the receipts returned by the tools, and every step is recorded in a transfer log as local or networked.

\paragraph{Small windows.} Windows of at most 4K tokens receive only core tools (web search and fetch, mail, messaging and meetings) and a shortened instruction set; windows of about 1K tokens receive no tool schemas, and web evidence is attached to the user turn instead.

\paragraph{Memory.} Memory is a local vector store partitioned by user, thread and embedding model, and retrieval runs exact cosine similarity within the caller's partition. Each turn recalls at most five conversation chunks of up to 2,000 bytes and at most three note passages within an 8\,KiB budget. The sensitive-data scanner covers 31 categories, including credentials and government, financial and medical identifiers, and can highlight or mask them.

\paragraph{Comparison with the default agent loop.} Table~\ref{tab:context-design} contrasts Log-Structured Context with the default context handling of the OpenCode loop on which ESPA builds.

\begin{table}[h]
\centering\small
\caption{Context handling in the default OpenCode loop and in Log-Structured Context (LSC). Both run the same tools against the same local model endpoint.}
\label{tab:context-design}
\begin{tabularx}{\linewidth}{@{}l>{\raggedright\arraybackslash}X>{\raggedright\arraybackslash}X@{}}
\toprule
 & OpenCode default & LSC \\
\midrule
Earlier assistant turns & re-serialized from parsed messages & replayed as the model's raw output \\
Message send times & not included & rendered once and stored \\
History over budget & summarized by the model & oldest rounds dropped to 60\% of budget, cut kept \\
Removed tool steps & folded into the summary & ledger of at most ten lines \\
Single input over window & rejected by the runtime & extractive folding in the engine \\
Tools in small windows & all enabled tools & core tools only up to 4K tokens \\
Recalled and retrieved text & plain context & delimited and labeled untrusted \\
Credentials & visible if in context & held in a local vault, never in the prompt \\
\bottomrule
\end{tabularx}
\end{table}

\paragraph{Proof of Proposition~\ref{prop:tradeoff}.} Consider an append-only log of capacity $B$ that grows by $\Delta \ll B$ tokens per turn and is cut to $\rho B$, with $\rho \in [0,1)$, whenever it exceeds $B$. A cut invalidates the cached prefix, so the retained $\rho B$ tokens are prefilled again. The argument uses no property of the model or the device and therefore applies to any prefix cache over an append-only log.

\emph{Cost.} By Proposition~\ref{prop:amortized}, a cycle lasts $n = (1-\rho)B/\Delta$ turns and the amortized prefill per turn is $C(\rho) = \Delta/(1-\rho)$.

\emph{Utilization.} In the $k$-th turn after a cut the history holds $\rho B + k\Delta$ tokens, $k = 0, \dots, n-1$. The mean of this arithmetic sequence is $\rho B + (n-1)\Delta/2 = (1+\rho)B/2 - \Delta/2$, so that $u(\rho) = (1+\rho)/2$ up to a term of order $\Delta/B$.

\emph{Trade-off.} Substituting $1-\rho = 2(1-u)$ into $C(\rho)$ gives $C\,(1-u) = \Delta/2$, which is Equation~\ref{eq:tradeoff}.

\emph{Constrained optimum.} Since $C'(\rho) = \Delta/(1-\rho)^2 > 0$, $C$ is strictly increasing in $\rho$. The constraint $u(\rho) \ge \theta$ is equivalent to $\rho \ge 2\theta - 1$, so $C$ attains its unique minimum over the feasible set at $\rho^{*} = 2\theta - 1$, where $C^{*} = \Delta/\bigl(2(1-\theta)\bigr)$.

\emph{Weighted form.} Let $x = 1-\rho \in (0,1]$ and $J(x) = 1/x + \mu x$ with $\mu > 1$, where $1/x$ is the amortized prefill in units of its lower bound $\Delta$ and $x$ is the fraction of history discarded by a cut. Since $J''(x) = 2/x^3 > 0$, $J$ is strictly convex, and $J'(x) = -1/x^2 + \mu$ vanishes only at $x^{*} = \mu^{-1/2}$, which is therefore the unique global minimizer; at $x^{*}$ both terms equal $\sqrt{\mu}$. The minimizer $\rho^{*} = 1 - 1/\sqrt{\mu}$ coincides with the constrained optimum if and only if $\sqrt{\mu} = 1/\bigl(2(1-\theta)\bigr)$, that is, $\mu = 1/\bigl(4(1-\theta)^2\bigr)$. \qed

\emph{Instantiation and scope.} For $\theta = 0.8$, the proposition gives $\rho^{*} = 0.6$, $C^{*} = 2.5\Delta$ and $\mu = 6.25$. The target $\theta$ is a design choice, stating that the model should see on average 80\% of its budget; it is not derived from measurements. The result covers policies with a fixed cut fraction and does not rule out policies that vary $\rho$ across cycles.

\section{Log-Structured Context: Evaluation Details}
\label{app:context-eval}

\paragraph{Protocol.} Runtime reuse is measured on the MacBook Pro with Qwen3.6 (4-bit and BF16). Extractive folding is measured on the RTX 5090 laptop with Qwen3.6 (NVFP4), Qwen3.8 Flash-Next (3.50\,bpw) and DeepSeek-V4.1-Flash (2.00\,bpw), with greedy decoding and thinking disabled; requests with folding enabled and disabled alternate in the same worker, each pair uses a fresh system prefix, and follow-ups include the model's actual previous answer. Throughput overhead is measured on 9K-token inputs in a 256K window. Results for a 288K-token input are in Table~\ref{tab:compaction} (Section~\ref{sec:exp-context}).

\paragraph{Output rollover.} When a reply would cross the physical window, the engine keeps the full fitted prompt and the first twelfth and most recent third of the generated tokens, rebuilds the KV state for them, and continues within the same request and output stream; if the remaining output budget fits, no rollover occurs. In a 2,048-token window with about 1,560 prompt tokens and an output limit of 720 tokens, each model generates its full reply with two rollovers and then correctly answers a follow-up about the first item of its own list; the effective decode throughput including the pauses is 127.91, 33.56 and 12.74 tokens/s for the three models.

\paragraph{Failure cases.} Because excerpts are selected for the latest question, a follow-up after folding may select different spans and no longer match the previous KV state: in the 2,048-token window, follow-up TTFT rises from 1.73 to 5.41\,s for Qwen3.8 Flash-Next and from 1.02 to 4.10\,s for DeepSeek-V4.1-Flash. Extractive selection may drop entities or conditions that the question does not mention, and the folding tests are synthetic retrieval and correction tasks. On the Mac, standalone runners estimate input length from serialized bytes rather than from their tokenizer. Sensitive-data detection is pattern-based, and Context Capsules cannot yet be imported on another device.

\section{FusedSearch: Additional Details}
\label{app:search-queries}

\paragraph{Design comparison.} Table~\ref{tab:search-design} contrasts FusedSearch with a search-then-fetch loop. Fallback sources are Sogou and Mwmbl. Pages are read with a timeout of 3.5\,s each, PDF files and hosts that require a login are skipped, and site-specific readers return structured content for some sites. If no paragraph mentions the query, the beginning of the page is used. For models whose window is too small for tool schemas, ESPA runs the same search before inference and attaches the passages to the user's message. When local reading fails, a page may be re-read through a cloud reader that receives only the public URL; URLs that carry credentials are never sent.

\begin{table}[h]
\centering\small
\caption{A lookup in a search-then-fetch loop and in FusedSearch. Both use the same search sources and the same page reader.}
\label{tab:search-design}
\begin{tabularx}{\linewidth}{@{}l>{\raggedright\arraybackslash}X>{\raggedright\arraybackslash}X@{}}
\toprule
 & Search-then-fetch & FusedSearch \\
\midrule
Tool calls per lookup & one search plus one per page read & one \\
Waiting for sources & until every source returns & soft deadline 3\,s, hard deadline 6\,s \\
Page reading & sequential, one model round per page & parallel, 3.8\,s budget inside the call \\
Content returned & full page text, up to 12,000 characters each & matching passages, up to 900 characters per page \\
Repeated lookups & fetched again & cached for 10 minutes \\
Retrieved text in the prompt & plain & labeled untrusted \\
\bottomrule
\end{tabularx}
\end{table}

\paragraph{Queries.} The 20 queries are: ICLR 2027 submission deadline; DeepSeek V4 Pro 参数量 (parameter count); Python 3.14 release notes; 苹果 M5 Max 内存带宽 (Apple M5 Max memory bandwidth); SGLang RadixAttention prefix caching; LLMLingua-2 prompt compression; NVIDIA RTX 5090 Laptop GPU memory; Qwen3.6 35B A3B model card; io\_uring O\_DIRECT NVMe throughput; 北京 地铁 新线路 开通 (new Beijing subway lines); MLX LM Apple silicon release; Mixture of Experts offloading SSD; WebAssembly GC proposal status; 人民币 美元 汇率 今日 (CNY--USD exchange rate today); Rust 2024 edition features; llama.cpp GGUF quantization types; CUDA graphs conditional nodes; 上海 明天 天气预报 (Shanghai weather tomorrow); Hugging Face daily papers; OpenCode agent compaction. All measurements were taken from a single client on 10 December 2026.

\paragraph{Limitations.} The evaluation does not measure whether a model answers correctly from the selected passages, how often it calls \texttt{web\_fetch} afterwards, or the end-to-end latency with a model in the loop; each of the three additional rounds of search-then-fetch would also require the model to decode a tool call and prefill the fetched page. Passage selection is lexical, and search latency depends on the network and on third-party engines.

\section{ESPA in Use}
\label{app:use}

Table~\ref{tab:tasks} summarizes end-to-end tasks recorded in the ESPA macOS app with an on-device model; the recordings are available on the project page. Across these runs, only the paper search crossed the network, and only after the user approved it. On Windows, ESPA also books and verifies Tencent Meeting sessions, sends Outlook mail and delivers WeChat messages to named contacts after the user reviews the recipient and the payload; each action is reported as completed only after the application returns a receipt. Appendix~\ref{app:apps} lists the supported applications. These recordings demonstrate the system rather than measure task success rates.

\begin{table}[h]
\centering\small
\caption{Tasks recorded in the ESPA macOS app with an on-device model. ``Network'' lists what left the device; every network action was shown to the user before it ran.}
\label{tab:tasks}
\begin{tabular}{lp{0.55\linewidth}l}
\toprule
Task & What ESPA does & Network \\
\midrule
Choose a model & lists the local models, including DeepSeek-V4-Pro (1.6T), and loads the selected one & none \\
Write an email & drafts the email on the device with web search disabled; every step in the transfer log is local & none \\
Search new papers & fetches the day's Hugging Face Daily Papers and summarizes the top entries & one approved search \\
Hide sensitive data & detects a phone number, an identity number and an API key in a message and hides them & none \\
Write code & generates a Python program on the device, 768 tokens at 91 tokens/s & none \\
Run a command & asks before running a script in the terminal; the user cancels and nothing runs & none \\
Control a device & sends a line drawing to a Franka robot arm, which draws it on a whiteboard & local device API \\
\bottomrule
\end{tabular}
\end{table}

\section{Lessons from Building LUMI}
\label{app:lessons}

Several techniques that work well for smaller MoE models or server deployments did not help LUMI at trillion-parameter scale on a laptop. We describe them because each fails for a reason specific to this hardware and model regime.

\paragraph{Routing gives no usable look-ahead.} Prefetching experts ahead of use is a staple of MoE offloading systems~\citep{eliseev2023,edgemoe,promoe,moeinfinity}. On DeepSeek-V4-Pro (6 of 384 experts per layer), we evaluated candidate predictors specifically against double cache misses, the only experts whose prefetching could save time. The four hottest experts per layer in the heat table covered about 1\% of these misses, and the routes of the previous token covered none: both predictors point to hot experts that are already cached, whereas misses lie in the cold tail that routing history cannot anticipate. A cross-layer prefetcher that we built achieved a hit rate of roughly 2\%, where about 50\% would be needed to break even; its speculative reads contended with useful copies for host memory and PCIe bandwidth, slowing decoding by 20\%, and we removed it.

\paragraph{The caches are bound by capacity, not by policy.} Segmented LRU raised the host-cache hit rate by 1.9 percentage points but lowered the GPU hit rate, because its probation segment was smaller than the per-layer anchor region; the net change in token time was $-0.6\%$, within run-to-run noise. LFU was 78\% slower than LRU. Aging the heat table between requests had no effect, because the hottest expert of each layer stays the same across topics. Replaying a recorded routing trace against larger GPU pools showed the hit rate rising from 11\% at 88 slots to 26\% at 352 slots, and roughly 704 slots ($\approx$24\,GB) would be needed to reduce copy volume substantially. Routing in these models is flat enough that no small working set exists for a more elaborate policy to protect; only additional capacity helps.

\paragraph{The CPU is not a second accelerator.} Running selected experts on the CPU directly from host memory avoids PCIe transfers~\citep{fiddler,ktransformers}. On our reference laptop, however, CPU streaming read bandwidth measured 25.9\,GB/s, matching the host-to-device link, and our CPU expert kernel reached 10.7\,GB/s in isolation but only 3.7 to 7.5\,GB/s during concurrent copies, because both share the same memory controller. Once host-resident copies overlapped with SSD reads, moving computation to the CPU also removed almost nothing from the critical path. Hybrid CPU--GPU execution pays off on multi-channel servers, where host memory bandwidth far exceeds PCIe, but not on a consumer laptop.

\paragraph{Prefill should read only what it routes.} Streaming whole layers during prefill appears attractive when most experts are touched, yet chunking a prompt to fit the GPU forces each layer to be re-read for every chunk, because the host cache cannot hold an entire layer between chunks. On the same prompt, whole-layer prefill read 2.9$\times$ as many bytes as the wave path and took 2.2$\times$ as long (Appendix~\ref{app:lumi-prefill}).

\paragraph{The remaining limit is hardware.} At 1.81 tokens/s with a 120\,GiB host cache, more than half of a DeepSeek-V4-Pro token is spent waiting on the SSD, and most of the remaining exposed copy time comes from host memory-bandwidth contention between SSD reads and host-to-device copies. Streaming weights directly from NVMe into GPU memory would eliminate both the extra hop and the memory-bus contention. Our reference laptop does not support GPUDirect Storage, which leaves this path to future consumer hardware.

\cjkend

\end{document}